\pdfoutput=1
\documentclass[10pt]{article}
\usepackage{mafic-preprint}
\usepackage{amsmath,amssymb}
\usepackage{graphicx,booktabs,array,multirow,makecell,placeins}
\usepackage{algorithm,algpseudocode}

\begin{document}
\thispagestyle{plain}

\begin{paperfront}
\paperheading{Mask Fields in Video Diffusion Transformers:\\Diagnosing and Calibrating Internal Localization\\for Training-Free Editing}{Tong Zhang$^{1}$, Yuxuan Cheng$^{2}$, Bangjie Yin, Bo Li$^{3}$, Yun Peng$^{1,*}$}{$^{1}$Fudan University \quad $^{2}$The Chinese University of Hong Kong, Shenzhen \quad $^{3}$vivo\\$^{*}$Corresponding author.}
\abstractlabel Training-free video editors often turn subject-token cross-attention from a hand-picked transformer block into a spatio-temporal mask that restricts where generation may change. Probing video diffusion transformers across blocks, backbones, and model scales reveals that this attention signal does not behave like a coherent mask. Instead, it forms an unstable latent field that shatters into scattered spatial islands and shifts sharply between consecutive frames. Furthermore, intuitive layer heuristics fail in opposite directions. The extraction block hand-picked by FlowDirector is the most fragmented block in the network, whereas the most coherent block is an unselective trap that diffuses across much of the scene. Analyzing these failures exposes a structural split. Spatial fragmentation and temporal jitter are repairable after extraction, whereas missing figure-ground separation cannot be recovered by any smoother and must be resolved through layer selection. Natural transplants from image editing fail on video backbones as well, because video self-attention graphs are nearly fully connected across blocks and the frame axis is homogeneous rather than directional. We propose MAFIC, a training-free mask-field calibration framework that reads all signals from the editor's existing forward pass. MAFIC scores blocks by figure-ground separation under an area prior, merges spatial fragments through local attention-conductance diffusion guided by adjacent-token self-attention affinities, and aligns consecutive frames with zero-phase bidirectional exponential filtering. Across FiVE and TGVE-2023, MAFIC stabilizes the edit mask on nearly every video, improves both spatial overlap and temporal stability simultaneously over FlowDirector, reduces background edit leakage without degrading target synthesis, remains effective when external segmenters cannot operate on source-absent inserted objects, and allows FlowDirector's brute-force velocity averaging to be removed at a substantial latency reduction while still exceeding default mask quality on both axes.

\end{paperfront}

\begin{figure}[ht]
\centering
\includegraphics[width=\linewidth]{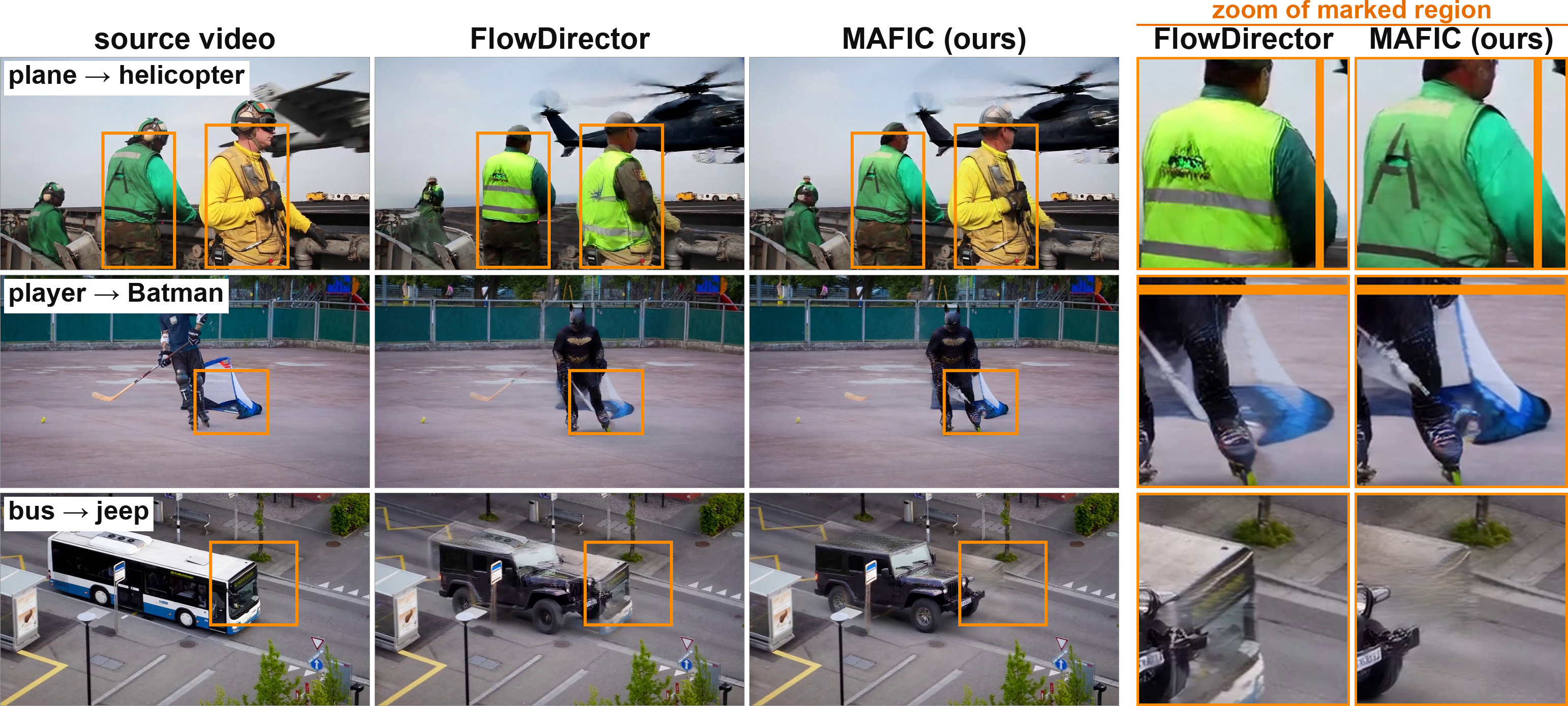}
\caption{Qualitative containment on FiVE object substitution pairs with identical seeds, prompts, and initial noise between FlowDirector and MAFIC so every difference traces to the mask field. Orange boxes mark regions outside the edited target (enlarged at right). FlowDirector repaints flight-deck crew clothing into high-visibility vests, erases part of the goal net behind the skater, and leaves a residual bus ghost fused onto the jeep. MAFIC performs the same edits while preserving each background region.}
\label{fig:teaser}
\end{figure}

\section{Introduction}

Pretrained video diffusion transformers built on diffusion and flow-matching formulations \citep{ddpm2020,ddim2021,scoresde2021,cfg2022,ldm2022,dit2023,flowmatching2023,rectifiedflow2023,sd32024} already generate high-fidelity video \citep{videodiffusion2022,makeavideo2023,videoldm2023,svd2023,animatediff2024,wan2025,cogvideox2024,hunyuanvideo2024}. In video editing, preserving unedited content outside the target change remains difficult \citep{fatezero2023,tokenflow2024,five2025}. A localized editor must substitute, insert, or remove a target object while leaving the surrounding scene intact.

A standard solution multiplies the edit update by a spatio-temporal mask that restricts where the video can change. One approach obtains this mask from an external segmentation model like SAM2 \citep{sam2_2024}. Another extracts it from the generator's own internal attention \citep{dift2023,flowdirector2025,dfvedit2025}. External segmenters apply only when the target object already appears in the source video. When a user asks to place a hat on a musician, no source frame contains a hat to segment, and open-vocabulary detectors queried for the absent item hallucinate high-confidence boxes on unrelated scene regions. In that source-absent setting, the generator's own cross-attention is the only localization signal available, and its accuracy determines how cleanly the edit stays contained.

Recent training-free editors like FlowDirector \citep{flowdirector2025} extract subject-token cross-attention from a hand-picked transformer block, pool it spatially, and threshold it into an edit mask. Figure~\ref{fig:teaser} shows the visual cost of treating that raw signal as a mask. With prompts, seeds, and initial noise held identical, FlowDirector's pooling mask lets edits escape the target region, repainting bystander vests on a flight deck, erasing a goal net behind a skater, and fusing a residual bus ghost onto a replacement jeep. Calibrating the internal mask field executes the same edits while preserving each background region.

Probing video diffusion transformers across layers, architectures, and parameter scales exposes why these failures happen and uncovers three counterintuitive properties of internal localization (Section~\ref{sec:motivation}, Figure~\ref{fig:probe}, and Table~\ref{tab:diag}). First, subject-token cross-attention forms an unstable spatio-temporal field rather than a coherent mask. Thresholded maps fracture into scattered islands per frame and share less than half their support across consecutive frames. Worse, heuristic layer selection fails at both extremes. FlowDirector's hand-picked extraction layer is the most fragmented block in the network, while the most coherent block is a diffuse trap that attends broadly to the background. The same failure pattern replicates on CogVideoX-2b and on Wan2.1-T2V-14B, where the hand-picked block's ranking collapses across model scale.

Second, these defects do not respond equally to post-processing, and standard image-editing refinements fail structurally when moved to video transformers. Spatial fragmentation and temporal jitter are repairable after extraction, whereas missing figure-ground separation is unrepairable because smoothing a diffuse field yields another diffuse field. Existing pipelines conflate these axes by gambling on a fixed layer, blurring space with isotropic pooling, and ignoring time. Attempting to transplant image-editing operators fails for clear architectural reasons. Global semantic-graph smoothing \citep{locatedit2025} degenerates because video-DiT self-attention affinity graphs are fully connected across almost every block, while timestep-style momentum amplifies motion flicker because the frame axis is homogeneous rather than monotonic like denoising steps.

Third, calibrating the mask field improves both localization quality and runtime efficiency. We introduce MAFIC (Mask-Field Calibration), a training-free framework summarized in Figure~\ref{fig:arch}. MAFIC reads every required signal from the single forward pass that the editor already runs, adding no training and no extra network evaluations. A separation-aware layer score ranks transformer blocks solely by figure-ground contrast under an area prior, nominating the block with the strongest unrepairable signal and avoiding both the diffuse coherence trap and the fragmented default layer. Next, two axis-matched operators repair the remaining defects. Attention-conductance diffusion smooths each frame along the model's own spatially adjacent self-attention affinities, merging disconnected islands while respecting object boundaries. Zero-phase bidirectional exponential filtering then aligns masks symmetrically across consecutive frames without dragging boundaries behind moving objects.

Evaluated on FiVE \citep{five2025} and TGVE-2023 \citep{tgve2023}, MAFIC stabilizes the edit mask across nearly every benchmark video and edit type (Tables~\ref{tab:main} and~\ref{tab:alltypes}). Full calibration combining layer selection with spatio-temporal repair beats FlowDirector simultaneously on spatial overlap and temporal stability (Table~\ref{tab:layersel}), reduces background edit leakage at the output level while keeping target synthesis tied (Tables~\ref{tab:output} and~\ref{tab:stdmetrics}), and improves localization in the source-absent insertion regime where external detectors hallucinate (Table~\ref{tab:external}). Because FlowDirector relies on brute-force velocity averaging over repeated noise resamples to suppress mask-field noise, structured calibration makes most of that compute unnecessary, yielding a large latency reduction while still outperforming the default configuration on both mask axes (Table~\ref{tab:efficiency}).

\section{Related Work}
\label{sec:related}

\paragraph{Training-free video editing and attention masks.}
Cross-attention maps serve as a standard internal localization signal in training-free editing \citep{prompt2prompt2023,attendexcite2023,daam2023}. This paradigm began in diffusion image editing through inversion \citep{sdedit2022,mokady2023nulltext,ju2024direct,rout2025semantic}, instruction tuning \citep{instructpix2pix2023,zhang2023magicbrush,sheynin2024emu}, and attention or feature control \citep{imagic2023,tumanyan2023plugandplay,cao2023masactrl,parmar2023pix2pixzero,xu2024inversionfree}, often relying on cross-attention or explicit masks to isolate the edit region \citep{diffedit2023,avrahami2023blended,yang2023paint,zhang2023adding}. Subsequent work extended attention-based editing to UNet video backbones \citep{tuneavideo2023,pix2video2023,text2videozero2023,stablevideo2023,rerender2023,codef2024,vidtome2024,anyv2v2024,fatezero2023,videop2p2024,editavideo2023} and rectified-flow video DiT editors, both inversion-based and inversion-free \citep{rfsolver2024,fireflow2025,unieditflow2025,dfvedit2025,flowdirector2025}. One line extracts attention from a hand-picked block, pools and thresholds it into a spatial mask, and steers the pretrained generator so unedited regions stay fixed \citep{editavideo2023,dfvedit2025,flowdirector2025}. Another pursues visual consistency by propagating features across frames \citep{tokenflow2024,flatten2024,rave2024} or delegating localization to an external tracker \citep{groundavideo2024}. External segmenters like SAM2 \citep{sam2_2024} and Grounded-SAM \citep{groundedsam2024} excel on visible objects already present in the source clip, yet cannot segment objects absent from the source video (Section~\ref{sec:exp_main}). Meanwhile, internal-mask pipelines continue to convert raw hand-picked attention maps directly into masks without addressing spatial fragmentation or temporal jitter \citep{editavideo2023,freemask2025,flowdirector2025}.

\paragraph{Layer selection and spatial refinement.}
Edge-preserving regularization of scalar fields has deep roots in classical image processing, spanning anisotropic diffusion \citep{peronamalik1990}, guided filtering \citep{guidedfilter2013}, the fast bilateral solver \citep{bilateralsolver2016}, and dense conditional random fields \citep{densecrf2011}. Recent image-editing and segmentation methods adapt related smoothing ideas to noisy attention maps \citep{locatedit2025,iseg2024,anchordiff2026}. In image editing, LOCATEdit \citep{locatedit2025} smooths cross-attention over a semantic self-attention affinity graph by grouping patches with similar attention and enforcing uniformity inside connected components. That mechanism requires the semantic graph to split into object-level components. On video DiTs, the same affinity graph is nearly fully connected across blocks, causing global semantic grouping to collapse toward a global average (Section~\ref{sec:spatial}). On layer selection, FreeMask \citep{freemask2025} selects among candidate masks rather than repairing a broken field, DiTCtrl \citep{ditctrl2025} averages across layers, and TV-LiVE \citep{tvlive2025} probes layer vitality via RoPE or bypass perturbations. MAFIC instead scores layers directly by mask-level figure-ground separation, the exact unrepairable quantity consumed by the editing pipeline.

\paragraph{Temporal consistency and evaluation.}
Existing temporal consistency methods rarely repair the edit mask itself. They stabilize outputs by propagating visual features across frames \citep{tokenflow2024,flatten2024,rave2024} or refreshing masks across denoising timesteps \citep{streamgve2025}. Denoising timesteps are orthogonal to the latent-frame axis where per-frame mask flicker manifests \citep{editavideo2023,freemask2025,flowdirector2025}. MAFIC treats cross-attention as a spatio-temporal scalar field on the latent grid, selects the extraction layer for unrepairable separation, and repairs fragmentation and flicker along space and time before masking the edit flow. We evaluate localization directly against per-frame ground-truth masks on FiVE \citep{five2025} alongside region-level containment metrics rather than relying solely on video-level CLIP scores, which barely register localization differences (Section~\ref{sec:exp_analysis}). As video editing expands toward trained unified models \citep{editverse2025,senorita2025,vace2025}, mask-field calibration provides drop-in internal localization machinery for any video DiT that must control where an edit acts.

\section{Motivation}
\label{sec:motivation}

\begin{figure}[t]
\centering
\includegraphics[width=\linewidth]{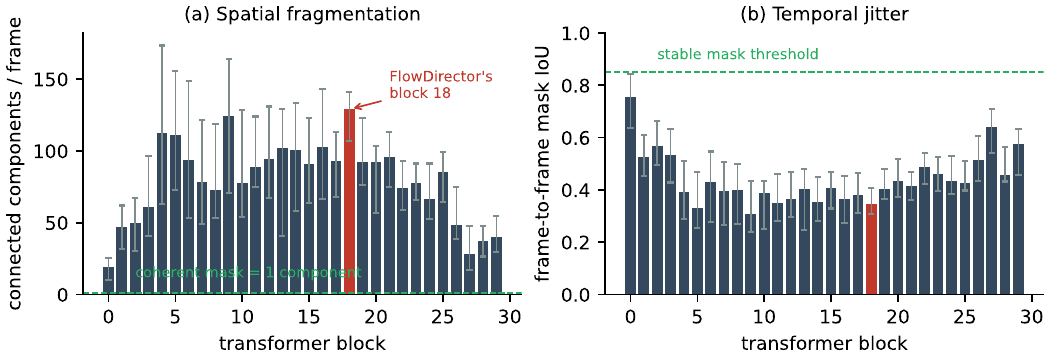}
\caption{Layer-wise probe of Wan2.1-T2V-1.3B cross-attention masks across all 30 transformer blocks (10 object prompts across 4 denoising steps, 1,200 maps on a $21 \times 30 \times 52$ latent grid). Panel (a) shows per-frame connected components of mean-thresholded masks where a coherent mask has 1 component. Panel (b) shows frame-to-frame mask IoU. FlowDirector's hand-picked block 18 (red) is the most fragmented block in the entire network (129 components per frame), while median consecutive-frame IoU sits at 0.436 and no block exceeds 0.76.}
\label{fig:probe}
\end{figure}

\paragraph{Probing internal localization.}
Before designing a calibration operator, we quantify how raw video-DiT cross-attention behaves as a mask. We probe Wan2.1-T2V-1.3B \citep{wan2025} in generation mode on object-centric prompts, extracting subject-token cross-attention maps across every transformer block and multiple denoising steps. Binarizing each map at its mean following FlowDirector \citep{flowdirector2025}, we measure spatial fragmentation via connected components per frame, temporal stability via frame-to-frame IoU of consecutive masks, figure-ground separation via normalized contrast between mean attention inside and outside the mask, and binarized mask area. Figure~\ref{fig:probe} plots per-block fragmentation and stability, Table~\ref{tab:diag} summarizes the probe measurements, and Appendix~\ref{app:gallery} visualizes raw binarized maps.

\paragraph{Spatial fragmentation.}
A coherent single-object mask consists of one connected component per frame. Across the Wan2.1 probe, thresholded cross-attention maps fracture into dozens of disconnected islands per frame (Table~\ref{tab:diag}). Rather than forming a contiguous object silhouette, raw subject-token attention behaves as a scattered constellation of patches, far worse than mild boundary noise.

\paragraph{Temporal instability.}
In the median across blocks, consecutive latent frames share less than half of their binarized mask support, and almost every block falls below three-quarters overlap (Figure~\ref{fig:probe} and Table~\ref{tab:diag}). The lone exception is an early diffuse block whose mask covers nearly half the frame. Because flow-steering editors apply the mask independently at each latent frame, frame-to-frame jitter feeds directly into temporal shimmer of the edited region. This mirrors the blend-mask flicker observed in UNet editors \citep{editavideo2023,freemask2025} and left unaddressed in DiT pipelines \citep{flowdirector2025,ditctrl2025}.

\begin{table}[t]
\centering
\caption{Cross-attention probe on Wan2.1-T2V-1.3B across 10 object prompts, 30 transformer blocks, and 4 denoising steps (1,200 subject-token maps on the $21 \times 30 \times 52$ latent grid). A coherent mask has 1 connected component and frame-to-frame IoU near 1. Separation measures normalized figure-ground contrast of mean attention inside versus outside the mean-thresholded mask.}
\label{tab:diag}
\small
\begin{tabular}{@{}lc@{}}
\toprule
Measured Property & Value \\
\midrule
Median connected components per frame & 77 \\
Median frame-to-frame mask IoU & 0.436 \\
Stability ceiling (best block frame-to-frame IoU) & 0.76 \\
FlowDirector block 18 components per frame & 129 (rank 30/30) \\
Coherence-trap block 0 separation and area & 0.213 (rank 30/30), 0.465 \\
Selected block 8 separation and area & 0.710 (rank 1/30), 0.217 \\
Selected block 8 components and frame-to-frame IoU & 73, 0.40 \\
\bottomrule
\end{tabular}
\end{table}

\paragraph{Layer choice as a third failure mode.}
Extracting masks from a hand-picked block creates a separate failure mode. Under our probe, FlowDirector's default extraction block is the single most fragmented block in the network, nearly doubling the probe-wide median component count, and ranks near the middle on figure-ground separation (Table~\ref{tab:diag}). Picking the cleanest block by coherence produces the opposite trap. The earliest block achieves the lowest component count and highest frame-to-frame overlap, yet yields the worst figure-ground separation in the entire network and spans nearly half the spatial grid. Applying that diffuse mask leaks the edit across the background. Layer selection therefore cannot rely on manual visual picking or raw smoothness heuristics, and must instead target figure-ground separation directly.

\paragraph{Generality across backbones and scales.}
Repeating the identical probe on CogVideoX-2b \citep{cogvideox2024}, an MM-DiT architecture read at the text-to-video attention quadrant, reproduces every qualitative failure (Appendix~\ref{app:cog} and Table~\ref{tab:diagcross}). Maps fracture into tens of components per frame, frame-to-frame IoU hits the same stability ceiling, and a coherence trap emerges at the final block where temporal stability peaks while figure-ground separation collapses to the network minimum. Scaling Wan2.1 up to Wan2.1-T2V-14B yields the same pattern (Appendix~\ref{app:wan14b} and Table~\ref{tab:14b}). Both fragmentation and jitter persist, the hand-picked block from the smaller model plunges near the bottom of the layer ranking, and the separation-nominated block transfers cleanly to end-to-end editing wins on every tested clip. Mask-field instability is a structural property of video-DiT attention fields across architectures and scales.

\paragraph{Repairable versus unrepairable defects.}
These observations divide mask-field defects into two classes. Spatial fragmentation and temporal jitter are repairable after extraction. Moving attention mass locally along object structure merges scattered islands within a frame, and temporal filtering aligns masks across consecutive frames. Missing figure-ground separation is unrepairable. Smoothing a diffuse field produces another diffuse field and cannot create foreground contrast that a layer never encoded. Simple thresholding fixes neither class, while isotropic average pooling trades fragmentation for spatial blur without addressing temporal jitter or missing separation. This structural split motivates MAFIC in Section~\ref{sec:method}, which selects the extraction block for unrepairable separation and repairs fragmentation and jitter along their native spatial and temporal axes.

\section{Method}
\label{sec:method}

\begin{figure}[t]
\centering
\includegraphics[width=\linewidth]{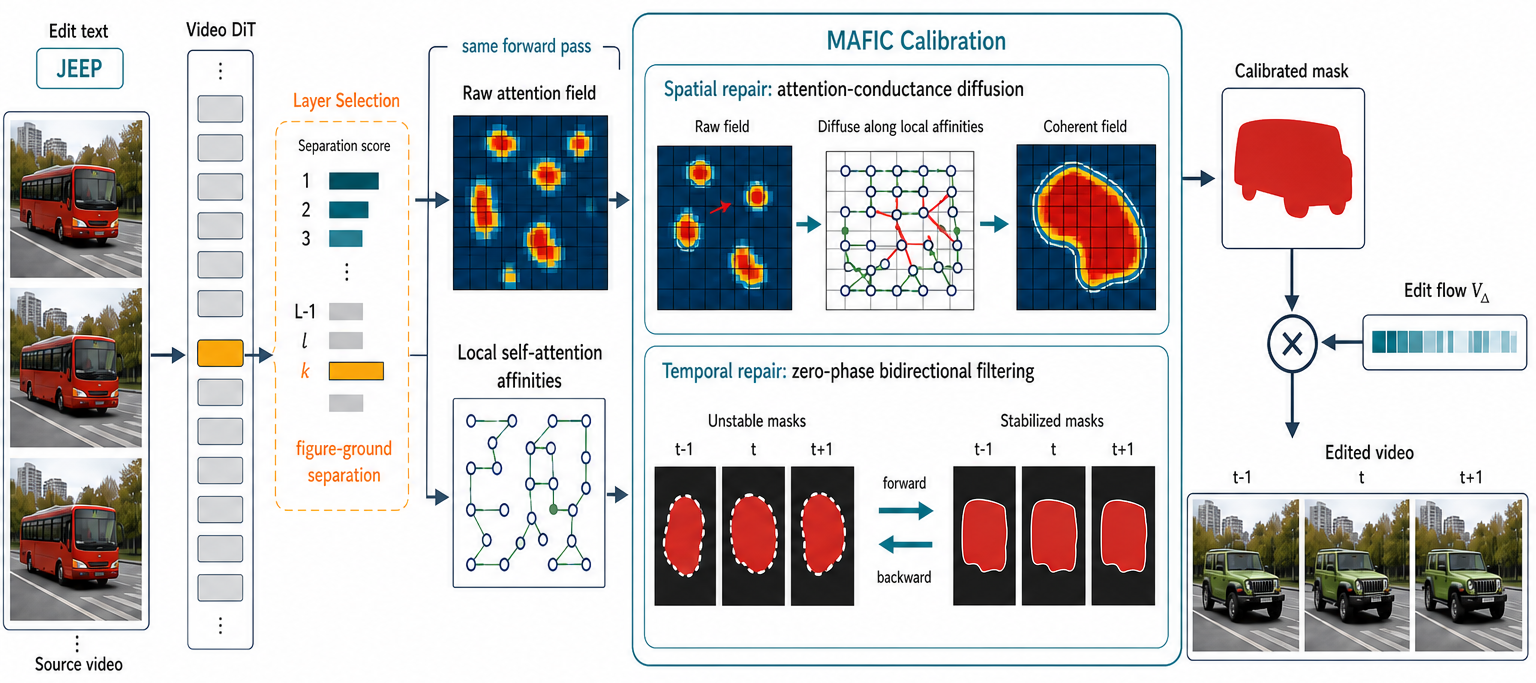}
\caption{Overview of MAFIC mask-field calibration. All signals come from the same forward pass that FlowDirector already computes, adding no training and no extra network evaluations. A separation-aware probe score (Eq.~\eqref{eq:vital}) selects the extraction block for figure-ground separation. Spatial attention-conductance diffusion (Eqs.~\eqref{eq:energy} and~\eqref{eq:jacobi}) merges disconnected islands along local self-attention affinities, and zero-phase bidirectional filtering (Eq.~\eqref{eq:ema}) suppresses frame-to-frame jitter before the calibrated mask multiplies the edit flow $V_\Delta$.}
\label{fig:arch}
\end{figure}

Figure~\ref{fig:arch} summarizes MAFIC. The subject-token cross-attention field, the local self-attention affinities guiding spatial repair, and the offline statistics driving layer selection all come directly from the forward pass that the video editor already executes. Calibration adds no trainable parameters and no extra network evaluations, and its output feeds unchanged into the editor's existing thresholding and softening stages.

Let $H^{(t)} \in \mathbb{R}^{h \times w}$ denote the subject-token cross-attention map at latent frame $t \in \{1,\dots,T\}$ extracted from DiT block $\ell$, and let $H_0^{(t)}$ denote the raw unrefined map. Indices $i$ and $j$ denote spatial patch locations within a frame, and $\mathcal{N}_8(i)$ denotes the local eight-neighbor spatial set of patch $i$.

\subsection{Layer Selection}
\label{sec:layer}

Because post-hoc operators cannot recover figure-ground contrast that a layer lacks, block selection must prioritize separation directly. For each block $\ell$ on the offline generation probe, we measure the figure-ground separation $\mathrm{sep}(\ell) = (\mu_{\mathrm{in}} - \mu_{\mathrm{out}}) / (\mu_{\mathrm{in}} + \mu_{\mathrm{out}})$ comparing mean attention inside versus outside the mean-thresholded mask, together with the mean binarized mask area $\mathrm{area}(\ell)$. We rank blocks by
\begin{equation}
s(\ell) \;=\; z\bigl(\mathrm{sep}(\ell)\bigr) \;-\; z\bigl(\lvert \mathrm{area}(\ell) - a_0 \rvert\bigr), \qquad a_0 = 0.15,
\label{eq:vital}
\end{equation}
where $z(\cdot)$ denotes $z$-score normalization across all blocks and the area prior $a_0$ represents the typical spatial footprint of a foreground subject while penalizing diffuse background-covering maps.

Eq.~\eqref{eq:vital} intentionally omits spatial coherence and temporal stability terms. Both properties are repairable downstream (Sections~\ref{sec:spatial} and~\ref{sec:temporal}), and rewarding them pulls selection toward smooth yet unselective blocks. Adding a coherence reward selects the diffuse first block on Wan2.1. Under Eq.~\eqref{eq:vital}, the diffuse trap ranks last and FlowDirector's hand-picked block ranks near the middle, whereas the top-ranked block carries the strongest figure-ground separation in the network at near-prior area (Table~\ref{tab:diag}). Its remaining fragmentation and jitter match the exact defects our repair operators target. Sweeping the sole prior hyperparameter $a_0$ confirms that the nomination stays unchanged across a wide band around the default value, and both demotions hold across the entire tested range (Appendix~\ref{app:a0} and Table~\ref{tab:a0}). Unlike perturbation-based vitality probes \citep{tvlive2025}, Eq.~\eqref{eq:vital} directly scores the mask separation consumed by localized editing.

\subsection{Spatial Repair}
\label{sec:spatial}

We formulate spatial repair on each latent frame as minimizing a quadratic energy that balances fidelity to the raw attention field against smoothness along spatially adjacent, self-attention-affine directions,
\begin{equation}
E(H) \;=\; \alpha \,\lVert H - H_0 \rVert^2 \;+\; \gamma \sum_{(i,j):\, j \in \mathcal{N}_8(i)} A_{ij}\,(H_i - H_j)^2.
\label{eq:energy}
\end{equation}
Here $A_{ij}$ measures the within-frame self-attention affinity between adjacent patches $i$ and $j$. Using the RoPE-transformed queries and keys already computed during the editing forward pass, we evaluate attention logits strictly between each patch and its local neighborhood $\mathcal{N}_8(i)$ and apply softmax normalization over those neighbors. Computing only $8hw$ local affinities per frame incurs negligible overhead compared with full self-attention. We minimize Eq.~\eqref{eq:energy} via fixed-point Jacobi iterations,
\begin{equation}
H_i^{(k+1)} \;=\; \frac{\alpha\, H_{0,i} \;+\; 2\gamma \sum_{j \in \mathcal{N}_8(i)} \bar{A}_{ij}\, H_j^{(k)}}{\alpha \;+\; 2\gamma \sum_{j \in \mathcal{N}_8(i)} \bar{A}_{ij}}, \qquad \bar{A} = \tfrac{1}{2}(A + A^\top),
\label{eq:jacobi}
\end{equation}
with default energy weights $\alpha = 1$, $\gamma = 8$, and iteration count $K = 25$ (Algorithm~\ref{alg:refine}). Eq.~\eqref{eq:energy} adapts classical edge-aware regularization from anisotropic diffusion \citep{peronamalik1990}, the fast bilateral solver \citep{bilateralsolver2016}, and dense CRF potentials \citep{densecrf2011} to latent video transformers by replacing pixel gradients with the generator's own self-attention conductance field. At coarse latent resolution, RGB pixel boundaries are unavailable or misaligned, whereas local self-attention affinities are already present and allow attention mass to diffuse within an object while resisting bleed across object edges.

\begin{table}[t]
\centering
\caption{Offline operator comparison on the Wan2.1-T2V-1.3B generation probe. Spatial operators are measured per frame on blocks with captured self-attention (raw-field median 36.5 components). Attention-conductance diffusion reduces fragmentation six-fold at the lowest signal drift (roughly two thirds of $9 \times 9$ pooling) with less area inflation, while the semantic graph from image editing \citep{locatedit2025} merges barely one fifth of the fragments. Temporal operators are measured along frames across all 30 blocks. Zero-phase bidirectional EMA roughly doubles frame-to-frame IoU, whereas timestep-style momentum recovers under one tenth of that gain.}
\label{tab:operators}
\small
\setlength{\tabcolsep}{5pt}
\begin{tabular}{@{}llcccc@{}}
\toprule
Axis & Operator & Components $\downarrow$ & Drift $\downarrow$ & Area & F2F IoU $\uparrow$ \\
\midrule
\multirow{4}{*}{Spatial}
& Raw field & 36.5 & 0 & 0.392 & $-$ \\
& Avg-pool $9{\times}9$ & 1.5 & 0.328 & 0.450 & $-$ \\
& Semantic graph & 29.0 & 0.247 & 0.402 & $-$ \\
& \textbf{Conductance diffusion (ours)} & 6.0 & \textbf{0.217} & 0.422 & $-$ \\
\midrule
\multirow{4}{*}{Temporal}
& Raw field & $-$ & $-$ & $-$ & 0.427 \\
& Timestep momentum & $-$ & $-$ & $-$ & 0.464 \\
& Temporal Gaussian ($\sigma{=}1.5$) & $-$ & $-$ & $-$ & 0.836 \\
& \textbf{Zero-phase bidir.\ EMA (ours)} & $-$ & $-$ & $-$ & \textbf{0.845} \\
\bottomrule
\end{tabular}
\end{table}

\paragraph{Explicit spatial locality.}
The closest image-editing baseline, LOCATEdit \citep{locatedit2025}, refines cross-attention over a semantic graph linking patch pairs by top-$k$ self-attention similarity, followed by connected-component uniformity. On Wan2.1, that global semantic graph degenerates because it forms a single connected component at almost every block, reducing component-wise uniformity to a pull toward the global frame mean that barely reduces fragmentation (Table~\ref{tab:operators}). Restricting edges to the local neighborhood $\mathcal{N}_8(i)$ weighted by attention affinity unlocks the repair. Attention-conductance diffusion cuts fragmentation sharply while maintaining the lowest signal drift among competing operators and smaller area inflation than isotropic pooling (Table~\ref{tab:operators}). Semantic-graph refinement presupposes an affinity graph that separates into object-level clusters, a property common in image UNets that video DiTs do not exhibit.

\subsection{Temporal Repair}
\label{sec:temporal}

\paragraph{Matching the frame axis.}
Momentum-based aggregation is built for the diffusion timestep axis, where signal-to-noise ratio changes monotonically over denoising via accumulate-early, fade-late schedules and Nesterov look-ahead. Moving that design to the latent-frame axis fails both offline (Table~\ref{tab:operators}) and inside the editing pipeline (Section~\ref{sec:exp_ablation} and Table~\ref{tab:ablation}), performing almost identically to the unrepaired field. Unlike denoising timesteps, the latent-frame axis is homogeneous with a static object-persistence prior. Look-ahead extrapolation amplifies inter-frame fluctuations rather than damping them, and decaying schedules leave later frames unsmoothed.

\paragraph{Zero-phase bidirectional filtering.}
The natural smoother for a homogeneous frame axis is symmetric and zero-lag. We apply a zero-phase bidirectional exponential moving average along latent frames,
\begin{equation}
\begin{aligned}
\overrightarrow{m}^{(t)} &= \beta\, \overrightarrow{m}^{(t-1)} + (1-\beta)\, H^{(t)}, \qquad
\overleftarrow{m}^{(t)} = \beta\, \overleftarrow{m}^{(t+1)} + (1-\beta)\, H^{(t)}, \\
\widetilde{H}^{(t)} &= \tfrac{1}{2}\bigl(\overrightarrow{m}^{(t)} + \overleftarrow{m}^{(t)}\bigr),
\end{aligned}
\label{eq:ema}
\end{equation}
with smoothing factor $\beta = 0.75$ and boundary initialization $\overrightarrow{m}^{(1)} = H^{(1)}$ and $\overleftarrow{m}^{(T)} = H^{(T)}$. Averaging forward and backward passes cancels the phase lag of a causal exponential average, preventing mask boundaries from trailing behind moving subjects. Offline, Eq.~\eqref{eq:ema} roughly doubles frame-to-frame IoU over the raw field, and a symmetric temporal Gaussian behaves similarly (Table~\ref{tab:operators}), confirming that symmetric zero-lag smoothing along the frame axis drives the gain rather than a specific kernel shape.

\subsection{Pipeline Integration}
\label{sec:integration}

FlowDirector \citep{flowdirector2025} extracts cross-attention from a fixed middle block and applies spatial average pooling, mean thresholding, and distance-transform softening to produce the edit mask that multiplies the edit velocity difference $V_\Delta$ at each denoising step. We evaluate two integration modes. Operator mode performs a single drop-in substitution at FlowDirector's default extraction block, replacing spatial pooling with Eq.~\eqref{eq:jacobi} followed by Eq.~\eqref{eq:ema} to isolate operator quality cleanly. Full-calibration mode additionally moves extraction to the block nominated by Eq.~\eqref{eq:vital}, testing the complete select-and-repair pipeline (Section~\ref{sec:exp_layer}). In both modes, local affinities $A_{ij}$ come from the same forward pass that computes the edit flow, and thresholding, softening, and velocity steering stay unchanged. This keeps causal attribution exact and ensures MAFIC transfers directly to other mask-controlled video-DiT editors \citep{dfvedit2025,streamgve2025}.

\section{Experiments}
\label{sec:experiments}

\subsection{Experimental Setup}
\label{sec:exp_setup}

All primary editing experiments build on FlowDirector \citep{flowdirector2025} over Wan2.1-T2V-1.3B \citep{wan2025}, an inversion-free flow-steering editor whose spatial mask multiplies the edit velocity difference $V_\Delta$ at each denoising step. FlowDirector extracts cross-attention from its default middle block and applies spatial average pooling, mean thresholding, and distance-transform softening. Evaluation uses the FiVE benchmark \citep{five2025}, comprising real DAVIS-derived clips and generated clips spanning six edit types with per-frame ground-truth object masks, together with the object-change split of TGVE-2023 \citep{tgve2023} for cross-benchmark replication (Appendix~\ref{app:tgve}).

We measure localization directly through three mask-level metrics. They are mask mIoU against ground truth averaged across denoising steps, temporal stability defined as mean frame-to-frame IoU of consecutive binarized masks, and cross-step IoU capturing consistency across denoising steps. Our operator-mode comparison contrasts \textsc{pool} (FlowDirector's default pooling) against \textsc{full} (attention-conductance diffusion followed by zero-phase bidirectional EMA, with hyperparameters and compute settings listed in Table~\ref{tab:main} and Algorithm~\ref{alg:refine}), keeping thresholding and softening identical so every difference traces strictly to mask calibration. Section~\ref{sec:exp_layer} evaluates full calibration by moving extraction to the block nominated by Eq.~\eqref{eq:vital}. Because video-level CLIP metrics barely detect localization shifts (Section~\ref{sec:exp_analysis}), we evaluate output containment via region-level LPIPS \citep{lpips2018} and pixel L2 outside the dilated ground-truth mask, alongside the standard video-editing suite of Frame-Acc, PickScore \citep{pickapic2023}, CLIP-T \citep{clip2021}, CLIP-F, WarpSSIM over RAFT optical flow \citep{raft2020}, and $Q_{edit}$ following established video evaluation practice \citep{vbench2024,evalcrafter2024,flowdirector2025}. Paired runs share random seeds, prompts, and initial noise on A100-80GB GPUs under FlowDirector's official recipe, and statistical significance uses exact one-sided binomial sign tests over per-video wins.

\begin{table}[t]
\centering
\caption{Main results on FiVE object substitution (99 evaluable pairs on Wan2.1-T2V-1.3B with FlowDirector, 40 editing steps, 41 frames at $480 \times 832$). Operator-mode calibration replaces pooling at block 18 with conductance diffusion ($\alpha{=}1$, $\gamma{=}8$, 25 Jacobi iterations) and zero-phase bidirectional EMA ($\beta{=}0.75$). Temporal stability is mean frame-to-frame IoU of binarized masks. Calibration wins on 66/99 videos in mIoU (6 ties, $+5\%$ relative) and 98/99 videos in temporal stability ($+10\%$ relative).}
\label{tab:main}
\small
\begin{tabular}{@{}lccc@{}}
\toprule
Mask Module & mIoU $\uparrow$ & Temporal IoU $\uparrow$ & Cross-Step IoU \\
\midrule
Avg-pool (FlowDirector, $k{=}11$) & 0.167 & 0.774 & \textbf{0.834} \\
\textbf{MAFIC operator mode (ours)} & \textbf{0.175} & \textbf{0.853} & 0.800 \\
\bottomrule
\end{tabular}
\end{table}

\subsection{Main Results}
\label{sec:exp_main}

\paragraph{Object substitution.}
Table~\ref{tab:main} reports operator-mode results on the FiVE object substitution split. Calibration improves temporal stability on nearly every video and transfers outside FiVE without re-tuning, stabilizing the edit mask on every object-change clip of TGVE-2023 (Appendix~\ref{app:tgve} and Table~\ref{tab:tgve}). Spatial accuracy improves across the majority of substitution videos, with ties and minor regressions concentrated on small objects near the latent grid resolution floor (Section~\ref{sec:exp_analysis}). Cross-step IoU is slightly lower for \textsc{full} because the self-attention conductance field adapts to each step's representation, a deliberate trade for within-video coherence. Per-step mask traces show that FlowDirector's pooling mask degrades steeply during late denoising as video content crystallizes, whereas calibrated masks maintain steady frame-to-frame overlap throughout (Appendix~\ref{app:flicker} and Figure~\ref{fig:app_flicker}).

\begin{table}[t]
\centering
\caption{Mask-level results across all six FiVE edit types (261 evaluable pairs on Wan2.1-T2V-1.3B with FlowDirector at default block 18). Insertion represents the source-absent object localization regime where the target has no source pixels. Across all six edit types combined, temporal stability improves on 259 of 261 videos (over $99\%$, exact one-sided sign test $p{=}9.2\times10^{-75}$), including 9/9 on insertion ($+9\%$ relative, $p{=}2.0\times10^{-3}$, mIoU $+5\%$ relative on 7/9) and 10/10 on removal ($+13\%$ relative).}
\label{tab:alltypes}
\small
\setlength{\tabcolsep}{4.5pt}
\begin{tabular}{@{}llcccccc@{}}
\toprule
& & \multicolumn{2}{c}{mIoU $\uparrow$} & \multicolumn{2}{c}{Temporal IoU $\uparrow$} & \multicolumn{2}{c}{Wins (\textsc{full})} \\
\cmidrule(lr){3-4}\cmidrule(lr){5-6}\cmidrule(lr){7-8}
Edit Type & $n$ & \textsc{pool} & \textsc{full} & \textsc{pool} & \textsc{full} & mIoU & Temporal \\
\midrule
Substitution & 99 & 0.167 & \textbf{0.175} & 0.774 & \textbf{0.853} & 66/99 & 98/99 \\
Cross-category substitution & 48 & 0.136 & \textbf{0.139} & 0.774 & \textbf{0.857} & 31/48 & 47/48 \\
Color alteration & 46 & 0.145 & \textbf{0.156} & 0.754 & \textbf{0.853} & 33/46 & 46/46 \\
Material modification & 49 & 0.149 & \textbf{0.159} & 0.758 & \textbf{0.853} & 36/49 & 49/49 \\
Insertion (source-absent) & 9 & 0.215 & \textbf{0.226} & 0.800 & \textbf{0.869} & 7/9 & 9/9 \\
Removal & 10 & 0.234 & \textbf{0.237} & 0.761 & \textbf{0.861} & 5/10 & 10/10 \\
\bottomrule
\end{tabular}
\end{table}

\paragraph{All edit types and source-absent localization.}
Table~\ref{tab:alltypes} summarizes operator-mode performance across all six FiVE edit types. Cross-category substitution, color alteration, and material modification reproduce the substitution profile, stabilizing temporal overlap on almost every evaluable pair while improving spatial mIoU across each category. Across all six edit types combined, calibration improves temporal stability on nearly every tested video.

Insertion edits define a distinct regime we term source-absent object localization. When a prompt inserts an accessory like a hat on a musician, no source frame contains the target object, making every segmentation-based pipeline \citep{sam2_2024,groundedsam2024,groundavideo2024} structurally inapplicable because there are no source pixels to segment. The generator's own cross-attention to the target token provides the sole mask signal available. On FiVE insertion edits, calibration improves both mask accuracy and temporal stability across every video (Table~\ref{tab:alltypes} and Appendix~\ref{app:overlays}), while VLM-judged editing success under FiVE's GPT-4o-mini QA protocol stays comparable across both variants, confirming that the difference lies in localization rather than whether the insertion occurs.

An open-vocabulary detector does not rescue source-absent localization. Querying GroundingDINO \citep{groundingdino2024} on the source frames of every insertion video for the absent target returns an above-threshold bounding box on every frame, producing complete hallucination (Appendix~\ref{app:external} and Table~\ref{tab:external}). Worse, these hallucinations are query-agnostic. On most insertion clips, the absent-object box almost coincides with the box returned for the source subject query, returning the entire bear for a cap, while on the rest it locks onto arbitrary salient background structure such as a lampshade. Confidence thresholds fail to separate absent-object hallucinations from true detections, showing that internal cross-attention is the sole localization signal that responds to the target query in this regime.

\paragraph{Removal edits.}
On FiVE removal edits, calibration stabilizes the edit mask on every clip with mIoU at parity (Table~\ref{tab:alltypes}). However, VLM-judged edit success on removal stays low and identical across both variants because FlowDirector's flow-steering mechanism often leaves the target object intact regardless of mask quality. Mask calibration controls where an edit acts rather than overcoming steering limitations of the host editor.

\subsection{Layer Selection}
\label{sec:exp_layer}

\begin{figure}[t]
\centering
\includegraphics[width=0.72\linewidth]{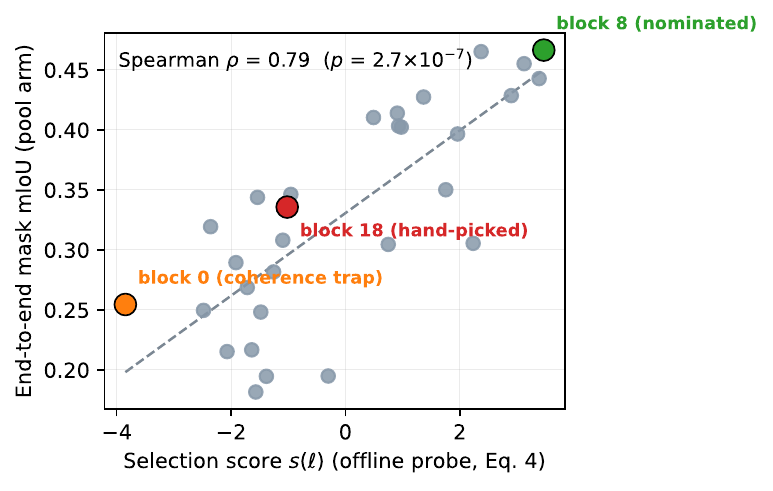}
\caption{Offline layer-selection score versus end-to-end mask mIoU across all 30 Wan2.1-T2V-1.3B blocks (5 substitution videos, shared seed and recipe). The offline score from Eq.~\eqref{eq:vital} correlates with deployed mask mIoU at Spearman $\rho{=}0.79$ ($p{=}2.7\times10^{-7}$). Its top-1 nominee (block 8, green) matches the sweep oracle with zero regret, FlowDirector's hand-picked block 18 (red) forfeits $28\%$ relative mIoU, and the coherence-trap block 0 (orange) is correctly demoted.}
\label{fig:scorecorr}
\end{figure}

\begin{figure}[t]
\centering
\includegraphics[width=0.74\linewidth]{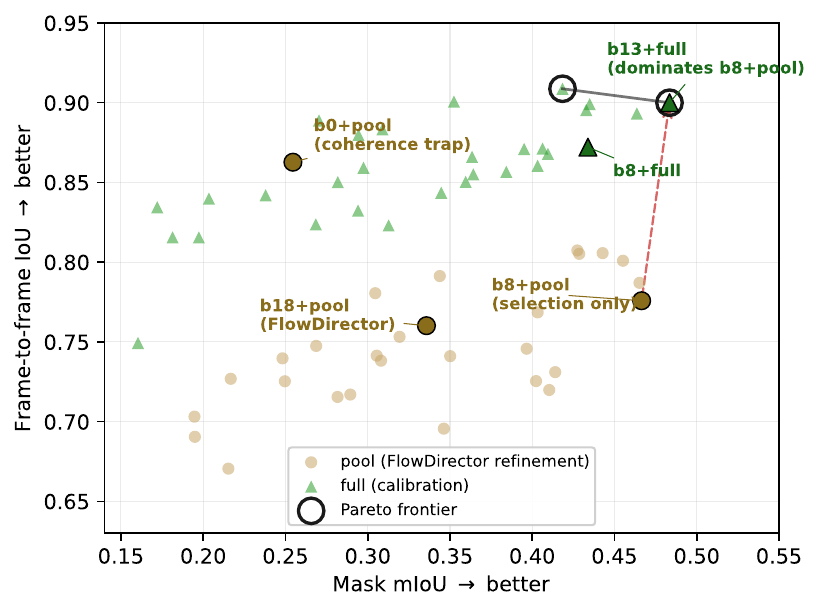}
\caption{Pareto frontier across all 60 end-to-end sweep configurations (2 refinement variants across 30 blocks) on the mIoU versus frame-to-frame IoU plane. Every Pareto-optimal operating point (open circles) uses MAFIC calibration. Selection alone (block 8 with pooling) is strictly dominated on both axes simultaneously by calibrated extraction (red arrow to block 13 with full calibration).}
\label{fig:pareto}
\end{figure}

\begin{table}[t]
\centering
\caption{End-to-end layer selection on the 25-video FiVE substitution subset with shared seeds and editing recipe. Selection alone (block 8 with pooling) lifts mIoU by $+45\%$ relative but drops temporal stability because block 8 retains repairable jitter. Full MAFIC calibration lifts mIoU by $+32\%$ relative over FlowDirector (winning 23/25 videos) and $+26\%$ over operator mode while achieving the highest temporal stability (winning 25/25 videos).}
\label{tab:layersel}
\small
\begin{tabular}{@{}lcc@{}}
\toprule
Configuration & mIoU $\uparrow$ & Temporal IoU $\uparrow$ \\
\midrule
Block 18 $+$ \textsc{pool} (FlowDirector) & 0.168 & 0.759 \\
Block 18 $+$ \textsc{full} (operator mode) & 0.176 & 0.849 \\
Block 8 $+$ \textsc{pool} (selection only) & \textbf{0.243} & 0.714 \\
\textbf{Block 8 $+$ \textsc{full} (full calibration)} & 0.222 & \textbf{0.852} \\
\bottomrule
\end{tabular}
\end{table}

\paragraph{Predictive power across all blocks.}
Offline on the Wan2.1 probe, Eq.~\eqref{eq:vital} demotes the diffuse coherence trap to last place, ranks FlowDirector's hand-picked block near the middle, and nominates an early-middle block with the strongest figure-ground separation despite heavy fragmentation and jitter (Table~\ref{tab:diag}). To verify whether that offline score predicts actual editing localization, we run an end-to-end sweep deploying every transformer block in the network through the editing pipeline with shared seeds. As Figure~\ref{fig:scorecorr} shows, the offline score correlates strongly with deployed mask mIoU, and its top-ranked nominee coincides with the oracle-best block of the entire sweep at zero regret, while the hand-picked baseline forfeits a substantial share of achievable overlap. Moreover, our repair operators remain layer-agnostic, improving temporal stability at every block across the entire network (Appendix~\ref{app:f2f_alllayers} and Figure~\ref{fig:f2f_alllayers}).

\paragraph{Full calibration versus selection alone.}
Table~\ref{tab:layersel} evaluates the full pipeline on the layer-selection substitution subset of FiVE. Moving extraction to the nominated block while keeping FlowDirector's pooling delivers the largest single spatial jump in mIoU, yet degrades temporal stability because the nominated block retains repairable jitter. Adding MAFIC's spatial and temporal operators recovers temporal stability to the highest level of any configuration while preserving most of the spatial gain, beating FlowDirector simultaneously on both axes and improving substantially over operator mode alone. Both stages are necessary. Selection without repair remains unstable, while repair without selection leaves figure-ground separation untapped. Figure~\ref{fig:pareto} confirms this as a Pareto result across the full sweep, where the entire Pareto frontier consists of calibrated configurations and selection-only extraction is strictly dominated. The same pipeline transfers across parameter scale on Wan2.1-T2V-14B, where Eq.~\eqref{eq:vital} selects an early-middle block and calibration improves both spatial overlap and temporal stability on every evaluated video (Appendix~\ref{app:wan14b} and Table~\ref{tab:14b}).

\subsection{Ablation Studies}
\label{sec:exp_ablation}

\begin{table}[t]
\centering
\caption{In-pipeline ablation on the 25-video FiVE substitution subset at block 18. The \textsc{transplant} variant applies timestep-momentum smoothing along the frame axis. Neither single operator beats FlowDirector pooling on both axes simultaneously, whereas the axis-matched combination improves both mIoU and temporal stability.}
\label{tab:ablation}
\small
\begin{tabular}{@{}lccc@{}}
\toprule
Mask Module & mIoU $\uparrow$ & Temporal IoU $\uparrow$ & Cross-Step IoU \\
\midrule
\textsc{raw} (mean threshold only) & 0.128 & 0.649 & 0.698 \\
\textsc{pool} (FlowDirector, $k{=}11$) & 0.168 & 0.759 & \textbf{0.824} \\
\textsc{spatial only} (conductance diffusion) & 0.165 & 0.687 & 0.762 \\
\textsc{temporal only} (bidir.\ EMA) & 0.146 & 0.810 & 0.720 \\
\textsc{transplant} (timestep momentum) & 0.130 & 0.669 & 0.700 \\
\textbf{\textsc{full}} (spatial $+$ temporal) & \textbf{0.176} & \textbf{0.849} & 0.796 \\
\bottomrule
\end{tabular}
\end{table}

Table~\ref{tab:ablation} isolates each component on the substitution subset at FlowDirector's default block. Raw mean-thresholded attention performs worst across every metric. Applying spatial conductance diffusion alone recovers mask accuracy near pooling yet leaves severe frame-to-frame flicker. Applying bidirectional temporal filtering alone boosts stability yet oversmooths spatial mIoU. Combining the two axis-matched operators is the sole configuration that outperforms FlowDirector on both spatial overlap and temporal stability simultaneously. Moving timestep-style momentum to the frame axis (\textsc{transplant}) yields results statistically indistinguishable from raw attention, matching the offline failure in Table~\ref{tab:operators}.

Extending this operator comparison across the complete FiVE benchmark with all ten mask modules running end-to-end confirms the same boundary (Appendix~\ref{app:operators_online} and Table~\ref{tab:operators_online}). Only MAFIC's joint spatio-temporal calibration beats pooling on mask mIoU while also improving temporal stability, whereas every transplanted image-editing refinement (semantic-graph smoothing \citep{locatedit2025}, guided filtering \citep{guidedfilter2013}, dense CRF \citep{densecrf2011}, Prompt-to-Prompt thresholding \citep{prompt2prompt2023}, iSeg \citep{iseg2024}, and DiffSeg) degrades deployed mask mIoU because those operators sacrifice figure-ground separation when suppressing fragments.

\subsection{Containment and Analysis}
\label{sec:exp_analysis}

\paragraph{Grid representation bounds and scale conditioning.}
To separate discretization limits of the coarse latent attention grid from localization errors of raw attention, Table~\ref{tab:gt_bounds} evaluates the exact piecewise-constant binary-grid representation upper bound and ground-truth temporal overlap across every official FiVE source video and frame. A binary mask on the latent grid can represent FiVE ground-truth objects up to high foreground IoU, far above raw or pooled attention mIoU, demonstrating that low baseline overlap stems primarily from poor internal localization rather than grid coarseness alone. At the same time, two mechanisms explain why temporal gains are uniform while operator-mode spatial gains depend on object scale. First, FlowDirector accumulates its edit mask as a union over refinement rounds, compressing per-step mIoU differences between fragmented and coherent masks while leaving frame-to-frame flicker untouched. Second, tiny objects spanning only a handful of latent cells approach the grid's local resolution floor where both methods fail identically, concentrating spatial wins on mid-sized and large objects. Source motion exerts a milder effect restricted to spatial win rates on the fastest clips, while temporal stability gains remain uniform across every motion tercile (Appendix~\ref{app:motion} and Table~\ref{tab:motion}).

\begin{table}[t]
\centering
\caption{Full-FiVE ground-truth representation bounds and temporal reference over all 100 official source videos, 419 cases, and 7,233 ground-truth frames (80 empty ground-truth frames retained with empty-union IoU defined as 1.0). The binary-grid oracle computes the exact maximum foreground IoU achievable by any piecewise-constant $30 \times 52$ binary grid upsampled via floor-index nearest-neighbor mapping. The area-downsample reference thresholds exact cell foreground coverage above 0.5. Ground-truth temporal reference measures adjacent-frame IoU across 7,133 original frame pairs alongside the constant full-frame mask control.}
\label{tab:gt_bounds}
\small
\setlength{\tabcolsep}{5pt}
\begin{tabular}{@{}lcc@{}}
\toprule
Reference Quantity (Full FiVE, 419 Cases / 100 Sources) & Case-Weighted & Source-Weighted \\
\midrule
$30 \times 52$ binary-grid oracle mIoU & 0.8465 & 0.8452 \\
Exact area-downsample reference mIoU & 0.8439 & 0.8425 \\
Ground-truth adjacent-frame IoU (7,133 pairs) & 0.8072 & 0.8048 \\
Ground-truth foreground area fraction & 0.0913 & 0.0897 \\
Constant full-frame mask GT IoU (frame IoU 1.000) & 0.0913 & 0.0897 \\
\bottomrule
\end{tabular}
\end{table}

\paragraph{Containment versus synthesis at the output level.}
Better localization should appear in edited videos as tighter containment inside the target object rather than stronger visual synthesis, which belongs to the generative flow itself. Figure~\ref{fig:teaser} and the multi-frame strips in Appendix~\ref{app:outputs} make this concrete. FlowDirector synthesizes the requested helicopter, Batman, and jeep, yet lets edits bleed onto crew vests, a background goal net, and the foreground road, whereas calibration produces the same targets with each background structure intact. Table~\ref{tab:output} quantifies this split on FiVE substitution. Background preservation outside the dilated ground-truth mask improves significantly under calibration in both perceptual LPIPS and pixel L2, while synthesis-side metrics (region-CLIP on the target crop and whole-frame CLIP) remain statistically tied.

\begin{table}[t]
\centering
\caption{Region-level and output-level evaluation on FiVE substitution (99 pairs). Calibration improves background preservation outside the dilated ground-truth mask in both perceptual LPIPS (72/99 wins, exact sign test $p{=}3.5\times10^{-6}$) and pixel L2 (63/99 wins, $p{=}4.3\times10^{-3}$), while synthesis-side metrics remain statistically tied.}
\label{tab:output}
\small
\begin{tabular}{@{}llcccc@{}}
\toprule
Level & Metric & \textsc{pool} & \textsc{full} & Wins & $p$ \\
\midrule
\multirow{2}{*}{Containment}
& Background LPIPS $\downarrow$ & 0.161 & \textbf{0.156} & 72/99 & $3.5{\times}10^{-6}$ \\
& Background L2 $\downarrow$ & 0.075 & \textbf{0.073} & 63/99 & $4.3{\times}10^{-3}$ \\
\midrule
\multirow{3}{*}{Synthesis}
& Region-CLIP (target) $\uparrow$ & 0.211 & 0.211 & 44/99 & n.s. \\
& CLIP-T $\uparrow$ & 0.285 & 0.284 & $-$ & n.s. \\
& CLIP-F $\uparrow$ & 0.943 & 0.944 & $-$ & n.s. \\
\bottomrule
\end{tabular}
\end{table}

\begin{table}[t]
\centering
\caption{Standard video-editing metrics on FiVE substitution, computed over all frames of every video following \citet{flowdirector2025} with RAFT flow for WarpSSIM. Top covers all 99 evaluable pairs at block 18 (WarpSSIM wins 70/99, $p{=}2.3\times10^{-5}$, and $Q_{edit}$ wins 65/99, $p{=}1.2\times10^{-3}$). Bottom covers the 25-pair layer-selection subset at block 8 (WarpSSIM improves $+3\%$ relative on 23/25 pairs, $p{=}9.7\times10^{-6}$). Every synthesis-side metric stays statistically tied within one percent relative.}
\label{tab:stdmetrics}
\small
\setlength{\tabcolsep}{3.5pt}
\begin{tabular}{@{}lcccccc@{}}
\toprule
Method & \makecell{Frame-\\Acc (\%) $\uparrow$} & \makecell{Pick-\\Score (\%) $\uparrow$} & \makecell{CLIP-T\\($\times 10^{-2}$) $\uparrow$} & \makecell{CLIP-F\\($\times 10^{-2}$) $\uparrow$} & \makecell{WarpSSIM\\($\times 10^{-2}$) $\uparrow$} & \makecell{$Q_{edit}$\\($\times 10^{-2}$) $\uparrow$} \\
\midrule
\multicolumn{7}{@{}l}{\textsc{99 substitution pairs at FlowDirector extraction block (block 18)}} \\
FlowDirector & 75.64 & \textbf{20.79} & 28.51 & \textbf{97.40} & 82.88 & 23.57 \\
\quad $+$ operator calibration & \textbf{76.05} & \textbf{20.79} & \textbf{28.56} & 97.36 & \textbf{83.28} & \textbf{23.72} \\
\midrule
\multicolumn{7}{@{}l}{\textsc{Layer-selection subset (25 pairs) at selected block (block 8)}} \\
FlowDirector & \textbf{78.81} & \textbf{20.67} & \textbf{28.44} & 97.29 & 82.19 & 23.27 \\
\quad $+$ full calibration & 77.90 & 20.65 & 28.11 & \textbf{97.43} & \textbf{84.66} & \textbf{23.71} \\
\bottomrule
\end{tabular}
\end{table}

Table~\ref{tab:stdmetrics} shows the identical signature under the standard video-editing suite. Synthesis-focused scores (Frame-Acc, PickScore, and CLIP-T) stay tied within a narrow margin, and CLIP-F saturates near its ceiling without resolving mask flicker. By contrast, structure-sensitive metrics respond directly. WarpSSIM against source optical flow and the composite score $Q_{edit}$ improve significantly under both operator calibration and full calibration, capturing reduced background bleed and steadier edit regions in output space.

\subsection{Compute Efficiency}
\label{sec:exp_efficiency}

\begin{table}[t]
\centering
\caption{Velocity-averaging sweep on 99 FiVE substitution pairs. FlowDirector averages edit velocity over $n_{\mathrm{avg}}$ noise resamples (4 DiT forwards per step per resample) to suppress mask noise. Dropping $n_{\mathrm{avg}}$ from 4 to 1 degrades pooling temporal IoU by 6.8 points (roughly $9\%$ relative), whereas calibration drops by 1.5 points (about $2\%$ relative). At $n_{\mathrm{avg}}{=}1$ (one quarter of the forwards and a $3.1\times$ latency reduction on an idle A100-80GB), calibrated masks beat FlowDirector's default $n_{\mathrm{avg}}{=}4$ on both axes simultaneously on 93/99 videos ($p{=}3.8\times10^{-21}$, $+27\%$ relative mIoU on 99/99, $+8\%$ relative stability on 93/99).}
\label{tab:efficiency}
\small
\setlength{\tabcolsep}{4.5pt}
\begin{tabular}{@{}lccccc@{}}
\toprule
$n_{\mathrm{avg}}$ & Forwards/Step & Speedup & Variant & mIoU $\uparrow$ & Temporal IoU $\uparrow$ \\
\midrule
\multirow{2}{*}{4 (default)} & \multirow{2}{*}{16} & \multirow{2}{*}{$1.0\times$} & \textsc{pool} & 0.167 & 0.774 \\
 & & & \textsc{full} & 0.175 & 0.853 \\
\midrule
\multirow{2}{*}{2} & \multirow{2}{*}{8} & \multirow{2}{*}{$1.9\times$} & \textsc{pool} & 0.183 & 0.742 \\
 & & & \textsc{full} & 0.192 & 0.846 \\
\midrule
\multirow{2}{*}{1} & \multirow{2}{*}{4} & \multirow{2}{*}{$3.1\times$} & \textsc{pool} & 0.202 & 0.706 \\
 & & & \textbf{\textsc{full}} & \textbf{0.212} & \textbf{0.837} \\
\bottomrule
\end{tabular}
\end{table}

FlowDirector mitigates mask-field noise through brute-force compute, averaging the edit velocity across repeated noise resamples at every denoising step. Table~\ref{tab:efficiency} sweeps the resample count $n_{\mathrm{avg}}$ across the FiVE substitution split. As $n_{\mathrm{avg}}$ decreases, FlowDirector's pooling stability drops steeply, revealing that velocity averaging acted primarily as an expensive stabilizer for an uncalibrated mask field. Because MAFIC supplies temporal and spatial structure directly, its stability barely shifts when resamples are removed. Running calibrated masks at a single noise sample cuts forward passes to one quarter and delivers a substantial end-to-end latency reduction while beating FlowDirector's default multi-resample configuration on both spatial mIoU and temporal stability across nearly every video (Table~\ref{tab:efficiency}). Output-level verification on the standard suite and VLM edit-success QA confirms that dropping redundant velocity resamples preserves synthesis quality while structure metrics continue to favor calibration, and qualitative clips show pooled masks dissolving into scattered fragments under compressed compute where calibrated masks stay coherent (Appendix~\ref{app:navgout}, Table~\ref{tab:navgout}, and Figure~\ref{fig:navgqual}).

\section{Conclusion}
\label{sec:conclusion}

Training-free video editors treat video-DiT cross-attention as a ready-made segmentation mask, yet probing across layers, architectures, and parameter scales shows that it behaves as an unstable latent field. Raw subject-token maps shatter into disconnected islands per frame, jitter sharply between consecutive frames, and expose opposite layer-selection failures where a hand-picked middle block is the most fragmented in the network while the smoothest block is an unselective diffuse trap. These defects split cleanly into repairable axes (spatial fragmentation and temporal jitter) and an unrepairable axis (missing figure-ground separation), explaining why isotropic pooling and transplanted image-editing operators fail structurally on video transformers.

MAFIC operationalizes this decomposition without training or extra forward passes. A separation-aware probe score nominates the block with the strongest figure-ground separation under an area prior, local attention-conductance diffusion repairs spatial fragmentation along the generator's own adjacent-token self-attention affinities, and zero-phase bidirectional exponential filtering suppresses temporal jitter symmetrically along latent frames. Across FiVE and TGVE-2023, MAFIC stabilizes the edit mask on nearly every video, improves both spatial overlap and temporal stability simultaneously over FlowDirector, reduces background edit leakage without disturbing target synthesis, provides the sole responsive localization signal in the source-absent insertion regime where external detectors hallucinate, and makes brute-force velocity averaging removable for a substantial speedup. Treating internal localization as field calibration rather than raw attention extraction offers a clean drop-in foundation wherever a video diffusion transformer must control where an edit acts.

\section*{Limitations}
\label{sec:limitations}

Generalization of spatial localization gains depends on object scale relative to the latent attention grid and on scene motion. Objects occupying only a tiny patch footprint sit near the local resolution floor where post-hoc calibration on the same latent grid cannot recover fine contours, while fast subject motion thins spatial win rates even as zero-phase temporal filtering keeps stability gains uniform. Generalization across edit operations is bounded by the host editor's generative steering. On object removal edits, calibrated masks stabilize localization reliably across clips, yet edits can still fail when flow steering preserves the source object regardless of mask quality.

Generalization across video architectures and editing pipelines also has clear scope boundaries. Our offline layer probe generalizes across model families and scales, reproducing fragmentation, temporal instability, and the diffuse coherence trap on both CogVideoX-2b and Wan2.1-T2V-14B, and end-to-end calibration transfers cleanly to Wan2.1-T2V-14B and to TGVE-2023. Full benchmark editing runs in this study evaluate FlowDirector on Wan2.1-T2V, leaving direct in-pipeline integration with additional mask-controlled video-DiT editors and non-Wan backbones to future work.

\bibliographystyle{plainnat}
\bibliography{refs}

\startappendix
\section{Calibration Algorithm}
\label{app:algo}

Algorithm~\ref{alg:refine} gives the step-by-step mask-field calibration operator executed inside FlowDirector. Both inputs come from the single forward pass FlowDirector already computes, and every step is a closed-form tensor operation requiring no training and no extra network evaluations.

\begin{algorithm}[ht]
\caption{Energy-driven spatio-temporal mask-field calibration}
\label{alg:refine}
\begin{algorithmic}[1]
\Require Raw cross-attention maps $H_0^{(1\dots T)} \in \mathbb{R}^{h\times w}$ per latent frame, RoPE-transformed self-attention queries $q$ and keys $k$ from the same forward pass, weights $\alpha{=}1$, $\gamma{=}8$, iteration count $K{=}25$, temporal factor $\beta{=}0.75$
\Statex Spatial repair via attention-conductance diffusion per frame $t$
\For{$t = 1 \dots T$}
  \State $A_{ij} \gets \mathrm{softmax}_{j \in \mathcal{N}_8(i)}\!\bigl(\langle q_i, k_j \rangle / \sqrt{d}\bigr)$ \Comment{$8hw$ local affinities}
  \State $\bar{A} \gets \tfrac{1}{2}(A + A^{\top})$ and $H \gets H_0^{(t)}$
  \For{$k = 1 \dots K$} \Comment{Jacobi updates, Eq.~\eqref{eq:jacobi}}
    \State $H_i \gets \bigl(\alpha H_{0,i}^{(t)} + 2\gamma \textstyle\sum_{j \in \mathcal{N}_8(i)} \bar{A}_{ij} H_j\bigr) \big/ \bigl(\alpha + 2\gamma \textstyle\sum_{j \in \mathcal{N}_8(i)} \bar{A}_{ij}\bigr)$
  \EndFor
  \State $H^{(t)} \gets H$
\EndFor
\Statex Temporal repair via zero-phase bidirectional EMA (Eq.~\eqref{eq:ema})
\State $\overrightarrow{m}^{(1)} \gets H^{(1)}$ and $\overrightarrow{m}^{(t)} \gets \beta \overrightarrow{m}^{(t-1)} + (1-\beta) H^{(t)}$ for $t = 2 \dots T$
\State $\overleftarrow{m}^{(T)} \gets H^{(T)}$ and $\overleftarrow{m}^{(t)} \gets \beta \overleftarrow{m}^{(t+1)} + (1-\beta) H^{(t)}$ for $t = T{-}1 \dots 1$
\State $\widetilde{H}^{(t)} \gets \tfrac{1}{2}\bigl(\overrightarrow{m}^{(t)} + \overleftarrow{m}^{(t)}\bigr)$ for all $t$
\State \Return $\widetilde{H}^{(1\dots T)}$ \Comment{Feeds FlowDirector mean threshold and softening unchanged}
\end{algorithmic}
\end{algorithm}

\section{Raw Attention Fields}
\label{app:gallery}

\begin{figure}[ht]
\centering
\includegraphics[width=\linewidth]{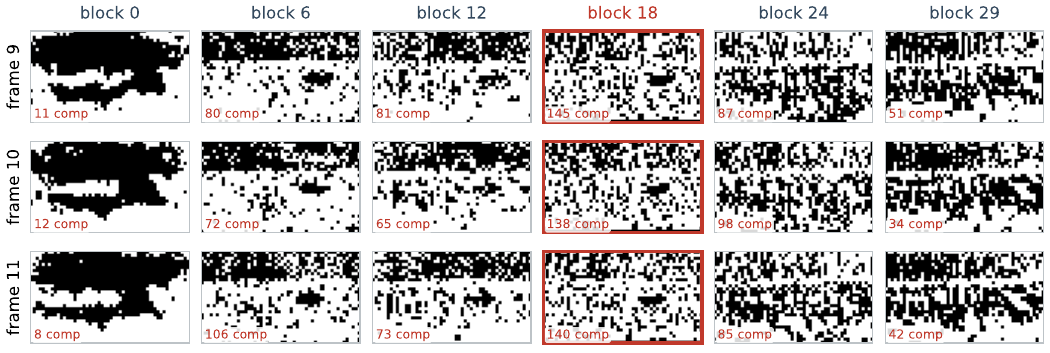}
\caption{Raw mean-thresholded subject-token cross-attention masks (black denotes mask support) on Wan2.1-T2V-1.3B for the prompt ``a red fox runs across a snowy field'' (token fox, denoising step 12) across 6 blocks (columns) and 3 consecutive latent frames (rows). Panel annotations give connected-component counts. Block 18 (red box) is FlowDirector's hand-picked extraction layer ($\approx 140$ components per frame), whereas block 0 has 8 to 12 components by covering broad unselective background.}
\label{fig:app_gallery}
\end{figure}

Figure~\ref{fig:app_gallery} visualizes raw mean-thresholded subject-token cross-attention maps from the Wan2.1 generation probe across selected transformer blocks and consecutive latent frames. Both structural defects from Section~\ref{sec:motivation} appear immediately. Every mid-network block shatters into dozens of scattered islands, peaking at FlowDirector's default extraction block, while the earliest block appears smooth only because it covers a broad static background slab. Comparing adjacent rows reveals how scattered islands reshuffle from frame to frame.

\section{Second Backbone Study}
\label{app:cog}

\begin{figure}[ht]
\centering
\includegraphics[width=\linewidth]{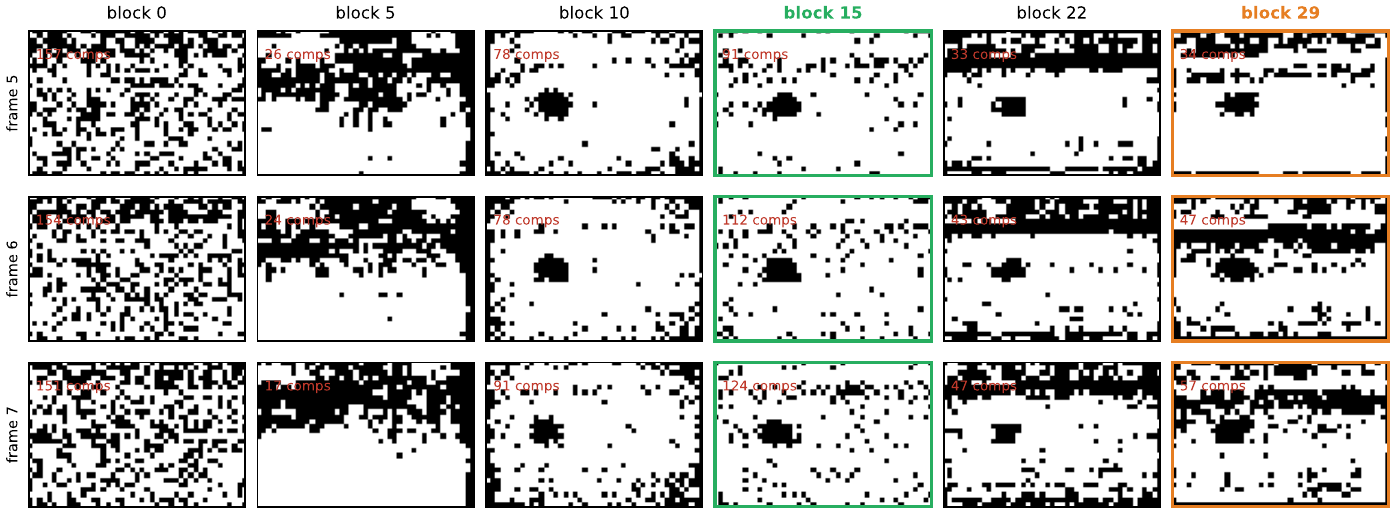}
\caption{Raw mean-thresholded subject-token masks on CogVideoX-2b (black denotes mask support, annotated with connected-component counts) across blocks (columns) and 3 consecutive latent frames (rows) at a mid denoising step. Block 0 is noise-like, mid-network blocks localize the subject yet fragment, block 29 (orange) forms the coherence trap with broad unselective bands, and block 15 (green) is nominated by Eq.~\eqref{eq:vital}.}
\label{fig:app_cog_gallery}
\end{figure}

\begin{figure}[ht]
\centering
\includegraphics[width=\linewidth]{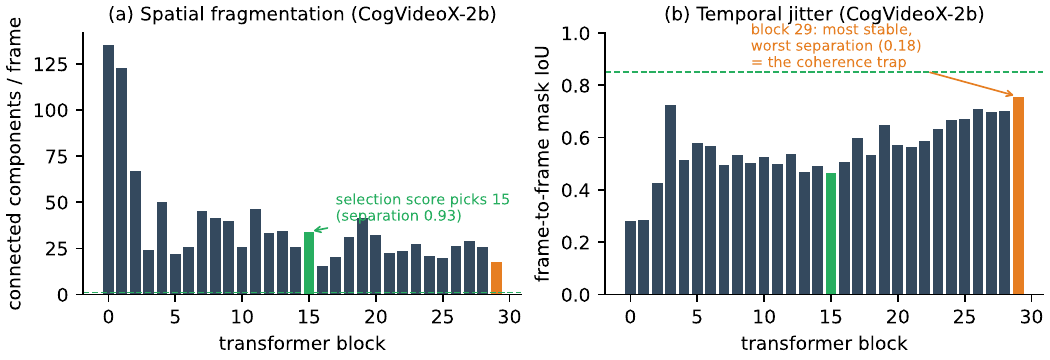}
\caption{Per-block probe on CogVideoX-2b under the same protocol as Wan2.1 (10 prompts, 30 blocks, 4 steps, 1,200 maps on a $13 \times 30 \times 45$ grid). Panel (a) shows spatial fragmentation (median 32 components per frame, exceeding 120 in early blocks). Panel (b) shows frame-to-frame IoU (median 0.559, maximum 0.757). Block 15 (green, separation 0.925) is nominated by Eq.~\eqref{eq:vital}, while block 29 (orange, separation 0.176, rank 29/30) replicates the diffuse coherence trap.}
\label{fig:app_cog}
\end{figure}

To verify whether mask-field defects generalize across architectures, we repeat the exact generation probe on CogVideoX-2b \citep{cogvideox2024}, an MM-DiT backbone where text and video tokens attend jointly without dedicated cross-attention blocks. Reading the text-to-video attention quadrant pooled over subject tokens replicates every qualitative finding from Wan2.1 (Table~\ref{tab:diagcross}, Figures~\ref{fig:app_cog_gallery} and~\ref{fig:app_cog}). Maps break into tens of connected components per frame, frame-to-frame overlap stops at the same stability ceiling, and the final transformer block acts as a coherence trap with the highest temporal overlap paired with the lowest figure-ground separation in the network. Eq.~\eqref{eq:vital} demotes that diffuse trap near the bottom and nominates a mid-network block carrying high separation.

\begin{table}[t]
\centering
\caption{Cross-backbone probe summary under the identical protocol (10 object prompts, 30 blocks, 4 denoising steps, 1,200 subject-token maps each). CogVideoX-2b uses an MM-DiT architecture read at the text-to-video quadrant on its $13 \times 30 \times 45$ latent grid. Fragmentation, a sub-0.8 stability ceiling, a diffuse coherence trap, and a separation-selected mid-network block replicate across both backbones.}
\label{tab:diagcross}
\small
\begin{tabular}{@{}lcc@{}}
\toprule
Measured Property & Wan2.1-T2V-1.3B & CogVideoX-2b \\
\midrule
Attention source & Cross-attention & MM-DiT text$\to$video \\
Median components per frame & 77 & 32 \\
Median frame-to-frame IoU & 0.436 & 0.559 \\
Best-block frame-to-frame IoU & 0.76 & 0.76 \\
Coherence trap & Block 0 (sep.\ 0.213) & Block 29 (sep.\ 0.176) \\
Selection nominee & Block 8 (sep.\ 0.710) & Block 15 (sep.\ 0.925) \\
\bottomrule
\end{tabular}
\end{table}

\section{Area Prior Sensitivity}
\label{app:a0}

Eq.~\eqref{eq:vital} introduces a single prior hyperparameter $a_0$. Table~\ref{tab:a0} sweeps $a_0$ across a broad interval on the Wan2.1-T2V-1.3B probe. The top-ranked block stays fixed across a wide neighborhood around the default prior, moves only to adjacent blocks inside the same early-middle cluster for larger priors, and keeps both the diffuse coherence trap and FlowDirector's default block demoted across every tested value.

\begin{table}[t]
\centering
\caption{Sensitivity of the layer-selection score to the area prior $a_0$ on the Wan2.1-T2V-1.3B probe (1,200 maps). Block 8 stays rank 1 across $[0.05, 0.19]$, a three-fold span around the default $a_0{=}0.15$, with top-3 set $\{8, 10, 13\}$. Across every value in $[0.05, 0.30]$, block 0 stays rank 30/30 and block 18 stays rank 17/30.}
\label{tab:a0}
\small
\begin{tabular}{@{}lcccc@{}}
\toprule
$a_0$ Range & Top-1 & Top-3 & Block 8 Rank & Block 0 / 18 Rank \\
\midrule
$[0.05, 0.19]$ & 8 & $\{8, 10, 13\}$ & 1 & 30 / 17 \\
$[0.20, 0.22]$ & 10 & $\{10, 8, 13\}$ & 2 & 30 / 17 \\
$0.23$ & 11 & $\{11, 10, 8\}$ & 3 & 30 / 17 \\
$[0.24, 0.30]$ & 12 to 17 & Varies & 5 to 14 & 30 / 17 \\
\bottomrule
\end{tabular}
\end{table}

\section{Motion Sensitivity}
\label{app:motion}

To test whether bidirectional temporal filtering drags masks behind fast-moving subjects, we compute mean Farneback optical-flow magnitude per FiVE substitution source video and partition the dataset into slow, medium, and fast motion terciles (Table~\ref{tab:motion}). Temporal stability improves uniformly across every tercile and across the fastest clips, confirming that cancelling causal phase lag prevents boundary drag. Spatial mIoU gains stay positive in the mean across terciles while per-video win rates thin on the fastest motion tercile, acting as a mild secondary factor alongside object scale (Section~\ref{sec:exp_analysis}).

\begin{table}[t]
\centering
\caption{Calibration gains by source-video motion tercile across 99 FiVE substitution pairs (mean Farneback optical-flow magnitude scaled to the 832-pixel editing width). Temporal stability improves uniformly across all terciles, including all 10 fastest videos (up to 22.6 px/frame), while spatial win rates thin on the fastest tercile (worst delta $-1.3$ points among the top 10 fastest clips).}
\label{tab:motion}
\small
\begin{tabular}{@{}lccc@{}}
\toprule
Motion Tercile & Flow (px/frame) & $\Delta$mIoU (Wins) & $\Delta$f2f IoU (Wins) \\
\midrule
Slow & $[0.4, 3.0]$ & $+0.73$ (24/33) & $+7.5$ (33/33) \\
Medium & $[3.0, 7.8]$ & $+0.78$ (26/33) & $+8.6$ (32/33) \\
Fast & $[7.9, 22.6]$ & $+0.71$ (18/33) & $+7.4$ (33/33) \\
\bottomrule
\end{tabular}
\end{table}

\section{Layer Agnostic Repair}
\label{app:f2f_alllayers}

\begin{figure}[ht]
\centering
\includegraphics[width=\linewidth]{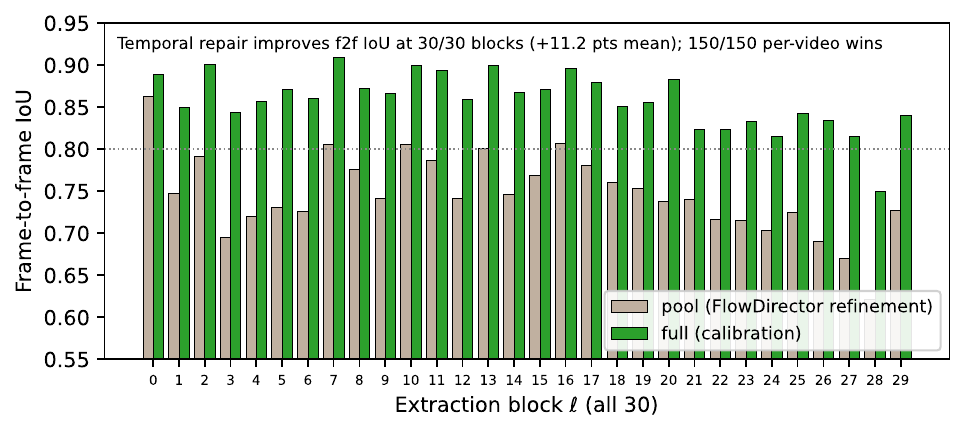}
\caption{Frame-to-frame mask IoU at all 30 extraction blocks of Wan2.1-T2V-1.3B (5 substitution videos, shared seeds). Calibration improves temporal stability at 30/30 blocks (mean $+11.2$ points, range $+2.6$ to $+14.8$) and wins 150/150 block-video pairs (exact sign test $p{=}7.0\times10^{-46}$), while operator-mode mIoU wins at 16/30 blocks.}
\label{fig:f2f_alllayers}
\end{figure}

The all-block sweep in Section~\ref{sec:exp_layer} tests whether temporal repair depends on a specific extraction block. Figure~\ref{fig:f2f_alllayers} plots deployed frame-to-frame IoU across every transformer block in Wan2.1-T2V-1.3B. Calibration raises temporal stability at every single block and across every individual block-video pair in the sweep, confirming that bidirectional filtering acts as a layer-agnostic temporal repair operator while layer selection provides the main spatial lever.

\FloatBarrier
\section{Cross Scale Replication}
\label{app:wan14b}

\begin{figure}[ht]
\centering
\includegraphics[width=\linewidth]{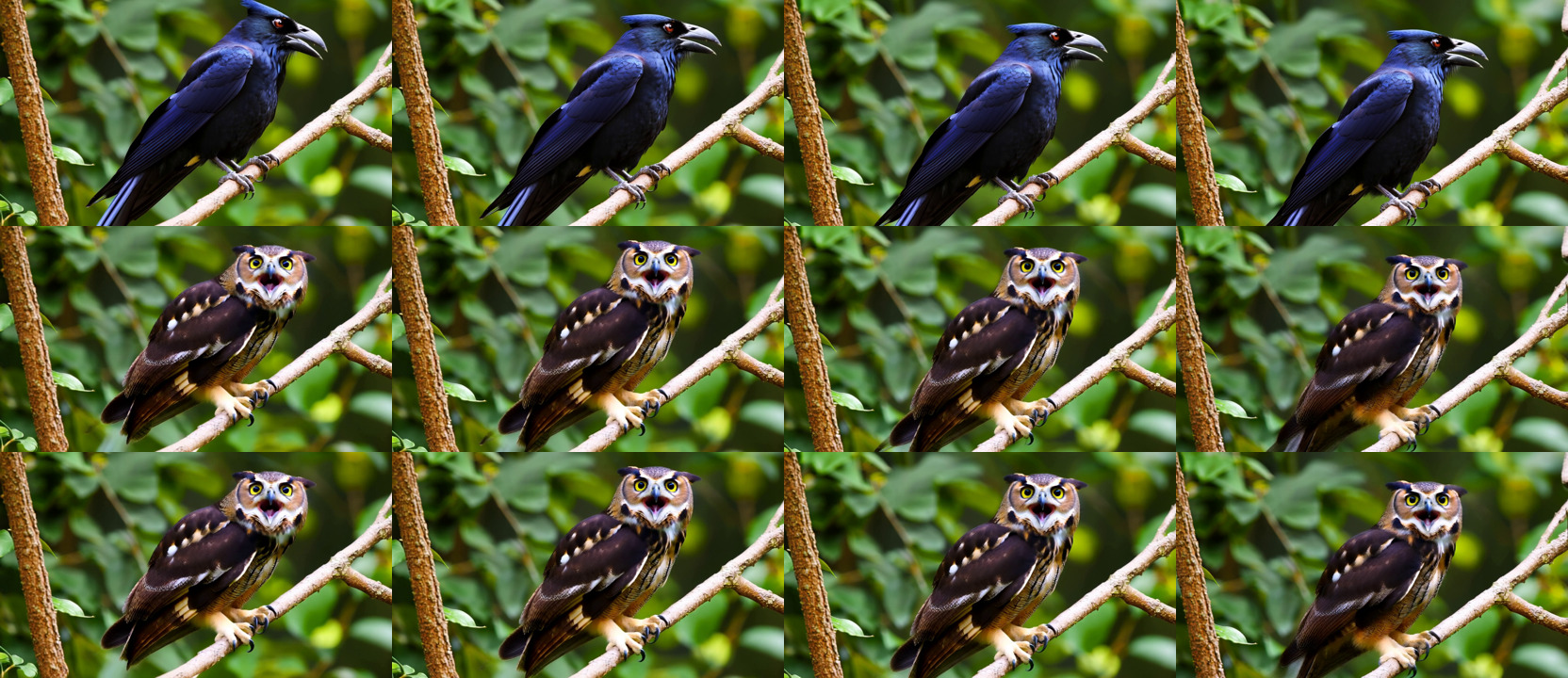}
\caption{End-to-end Wan2.1-T2V-14B editing on \texttt{0095\_A\_crow} (crow to owl, largest per-video gain in Table~\ref{tab:14b}). Rows show source video (top), FlowDirector pooling (middle), and MAFIC calibration (bottom), both extracting at nominated block 7.}
\label{fig:app_14b_crow}
\end{figure}

\begin{figure}[ht]
\centering
\includegraphics[width=\linewidth]{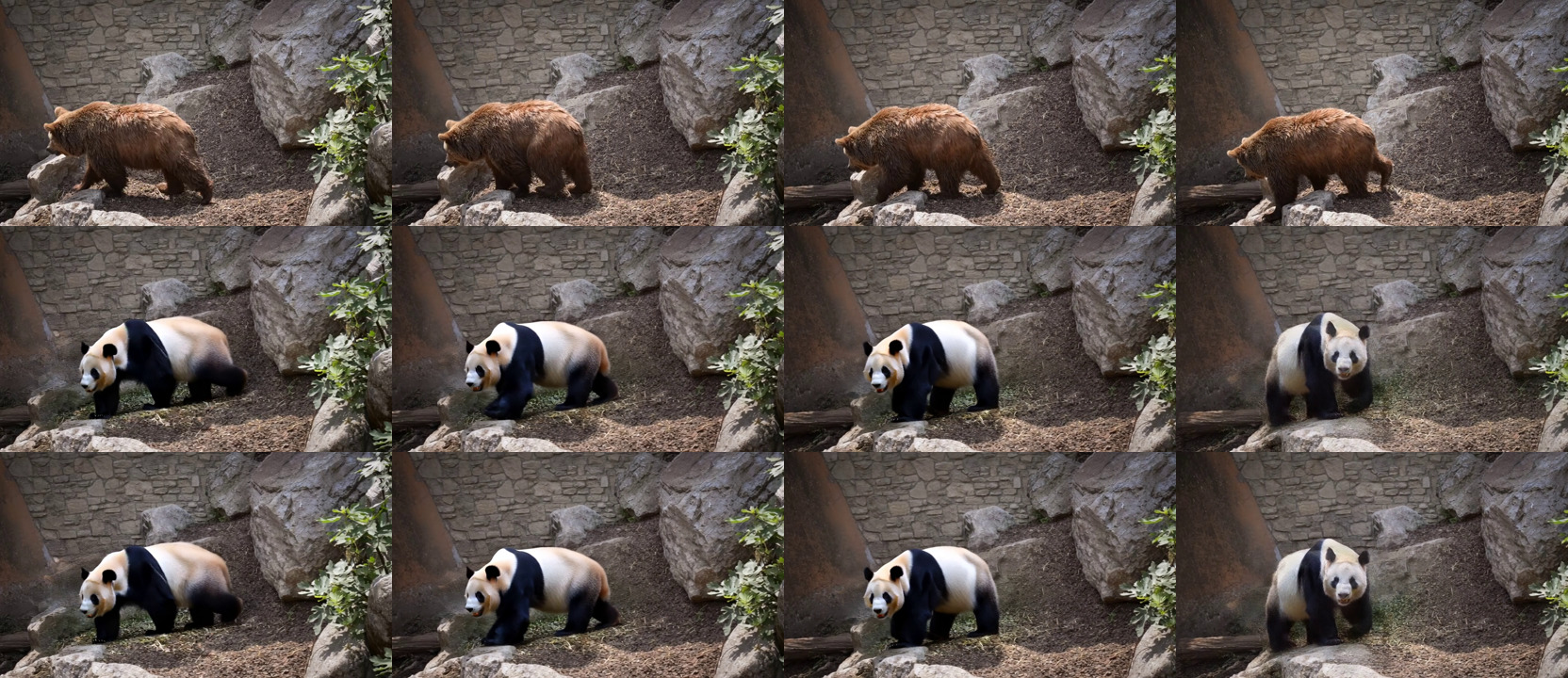}
\caption{End-to-end Wan2.1-T2V-14B editing on \texttt{0009\_bear} (bear to panda) with source video (top), FlowDirector pooling (middle), and MAFIC calibration (bottom) at block 7.}
\label{fig:app_14b_bear}
\end{figure}

Repeating the generation probe on Wan2.1-T2V-14B confirms that both spatial fragmentation and temporal jitter persist at larger model scale, while FlowDirector's hand-picked extraction layer from the smaller backbone drops sharply in the layer ranking (Table~\ref{tab:14b}). Eq.~\eqref{eq:vital} again nominates an early-middle block with strong separation and repairable fragmentation. Deploying both pooling and calibration at that nominated block under FlowDirector's official 14B recipe shows calibration improving both mask mIoU and temporal stability on every tested video (Table~\ref{tab:14b}). Figures~\ref{fig:app_14b_crow} and~\ref{fig:app_14b_bear} display representative edited frame strips.

\begin{table}[t]
\centering
\caption{End-to-end calibration on Wan2.1-T2V-14B across six FiVE videos (five substitutions and one insertion) under the official 50-step 14B recipe. On the 40-block 14B probe, the median block has 129 components per frame and 0.33 frame-to-frame IoU (no block reaches 0.75), block 18 drops to rank 29/40 (separation 0.414), and Eq.~\eqref{eq:vital} nominates block 7 (rank 1/40, separation 0.781, area 0.269, 153 components, 0.29 frame-to-frame IoU). Both variants extract at block 7 with shared seeds and initial noise. Calibration improves mIoU ($+7\%$ relative) and temporal stability ($+12\%$ relative) on 6/6 videos (exact sign test $p{=}1.6\times10^{-2}$ each).}
\label{tab:14b}
\small
\setlength{\tabcolsep}{4pt}
\begin{tabular}{@{}llcccc@{}}
\toprule
& & \multicolumn{2}{c}{Mask mIoU $\uparrow$} & \multicolumn{2}{c}{Temporal IoU $\uparrow$} \\
\cmidrule(lr){3-4}\cmidrule(lr){5-6}
Video & Edit & Pooling & Calibrated & Pooling & Calibrated \\
\midrule
\texttt{0001\_bus} & bus $\to$ jeep & 0.447 & \textbf{0.461} & 0.758 & \textbf{0.860} \\
\texttt{0007\_guitar-violin} & $+$ hat (insertion) & 0.449 & \textbf{0.472} & 0.817 & \textbf{0.898} \\
\texttt{0009\_bear} & bear $\to$ panda & 0.315 & \textbf{0.334} & 0.716 & \textbf{0.856} \\
\texttt{0046\_blackswan} & swan $\to$ duck & 0.232 & \textbf{0.248} & 0.787 & \textbf{0.897} \\
\texttt{0062\_elephant} & elephant $\to$ rhino & 0.312 & \textbf{0.340} & 0.820 & \textbf{0.888} \\
\texttt{0095\_A\_crow} & crow $\to$ owl & 0.469 & \textbf{0.528} & 0.819 & \textbf{0.898} \\
\midrule
Mean & & 0.371 & \textbf{0.397} & 0.786 & \textbf{0.883} \\
\bottomrule
\end{tabular}
\end{table}

\FloatBarrier
\section{Full Benchmark Operators}
\label{app:operators_online}

Table~\ref{tab:operators_online} scales the in-pipeline operator comparison from Section~\ref{sec:exp_ablation} to the entire official FiVE benchmark across all six edit types, evaluating ten mask-refinement operators end-to-end with identical seeds, prompts, initial noise, extraction block, threshold, and branch policy. Consistent with the offline operator analysis in Table~\ref{tab:operators}, only MAFIC's joint spatio-temporal calibration beats the pooling baseline on mask mIoU while also raising temporal stability. Every transplanted image-editing refinement reduces mask mIoU relative to pooling.

\begin{table}[t]
\centering
\caption{Full-benchmark in-pipeline operator comparison across all six FiVE edit types (419 pairs, 4,190 runs on Wan2.1-T2V-1.3B with FlowDirector at block 18, threshold $0.4$, $\gamma{=}8$, 25 iterations, $\beta{=}0.5$, single generation round $n_{\mathrm{avg}}{=}1$, seed 42). All 10 operators share seed, prompts, initial noise, extraction block, threshold, and branch policy. Wins count pairs beating \textsc{pool} on mask mIoU (one-sided exact sign test). Only \textsc{full} beats pooling on mIoU (228/419, $p{=}3.9\times10^{-2}$) while also improving temporal stability (269/419, $p{=}3.3\times10^{-9}$). Every image-editing operator transplanted to video DiTs degrades mIoU.}
\label{tab:operators_online}
\small
\setlength{\tabcolsep}{4pt}
\begin{tabular}{@{}lccccc@{}}
\toprule
Mask Module & mIoU $\uparrow$ & Temp.\ IoU $\uparrow$ & X-Step IoU & mIoU Wins & $p$ \\
\midrule
\textbf{\textsc{full}} (ours, spatial $+$ temporal) & \textbf{0.2797} & 0.9117 & 0.7627 & 228/419 & $3.9{\times}10^{-2}$ \\
\textsc{pool} (FlowDirector) & 0.2702 & 0.9034 & 0.7974 & $-$ & $-$ \\
\textsc{bilateral} (spatial only) & 0.2520 & 0.8844 & 0.7449 & 129/419 & $1.0$ \\
\textsc{locatedit} (semantic graph) & 0.2492 & 0.8886 & 0.7387 & 123/419 & $1.0$ \\
\textsc{diffseg} (external) & 0.2447 & 0.8768 & 0.6305 & 133/419 & $1.0$ \\
\textsc{iseg} (external) & 0.2282 & 0.8982 & 0.7447 & 78/419 & $1.0$ \\
\textsc{p2p} (external) & 0.1461 & 0.9077 & 0.8398 & 21/419 & $1.0$ \\
\textsc{guided filter} (external) & 0.1459 & 0.9013 & 0.8160 & 18/419 & $1.0$ \\
\textsc{dense crf} (external) & 0.1296 & 0.8962 & 0.8273 & 9/419 & $1.0$ \\
\textsc{pool} legacy (mean-thr) & 0.1532 & \textbf{0.9287} & \textbf{0.8986} & 26/419 & $1.0$ \\
\bottomrule
\end{tabular}
\end{table}

\FloatBarrier
\section{Cross Benchmark Replication}
\label{app:tgve}

To verify transfer outside FiVE, we evaluate operator-mode calibration on the object-change split of TGVE-2023 \citep{tgve2023} using identical seeds, prompts, and initial noise at FlowDirector's default extraction block (Table~\ref{tab:tgve}). Because TGVE-2023 ships no ground-truth object masks, we measure mask-level temporal stability alongside the standard output suite and VLM edit-success QA. Temporal stability improves on every single video without exception, while all synthesis-side output metrics and VLM edit success stay statistically tied, reproducing the localization-versus-synthesis split observed on FiVE.

\begin{table}[t]
\centering
\caption{Cross-benchmark replication on the 75 object-change videos of TGVE-2023 \citep{tgve2023} in operator mode at FlowDirector's default block 18 with shared seeds, prompts, and initial noise. TGVE-2023 provides no ground-truth masks, so mask stability (mean frame-to-frame IoU) is evaluated alongside the standard output suite of \citet{flowdirector2025} and FiVE's VLM edit-success QA protocol. Temporal stability improves on 75/75 videos ($+9\%$ relative, exact sign test $p{=}2.7\times10^{-23}$), while every output metric and VLM edit success stay tied within one percent relative.}
\label{tab:tgve}
\footnotesize
\setlength{\tabcolsep}{2.4pt}
\begin{tabular}{@{}lcccccccc@{}}
\toprule
Method & \makecell{Mask Stab.\\($\times 10^{-2}$)} & \makecell{Frame\\Acc (\%)} & \makecell{Pick\\Score (\%)} & \makecell{CLIP-T\\($\times 10^{-2}$)} & \makecell{CLIP-F\\($\times 10^{-2}$)} & \makecell{Warp\\SSIM} & \makecell{$Q_{edit}$\\($\times 10^{-2}$)} & \makecell{Edit\\Succ (\%)} \\
\midrule
FlowDirector & 81.40 & \textbf{71.08} & \textbf{20.58} & 25.67 & 97.00 & 84.04 & 21.63 & \textbf{40.00} \\
$+$ operator cal. & \textbf{88.75} & 70.11 & 20.56 & \textbf{25.68} & \textbf{97.05} & \textbf{84.09} & \textbf{21.64} & \textbf{40.00} \\
\bottomrule
\end{tabular}
\end{table}

\FloatBarrier
\section{Compressed Compute Outputs}
\label{app:navgout}

\begin{figure}[ht]
\centering
\includegraphics[width=\linewidth]{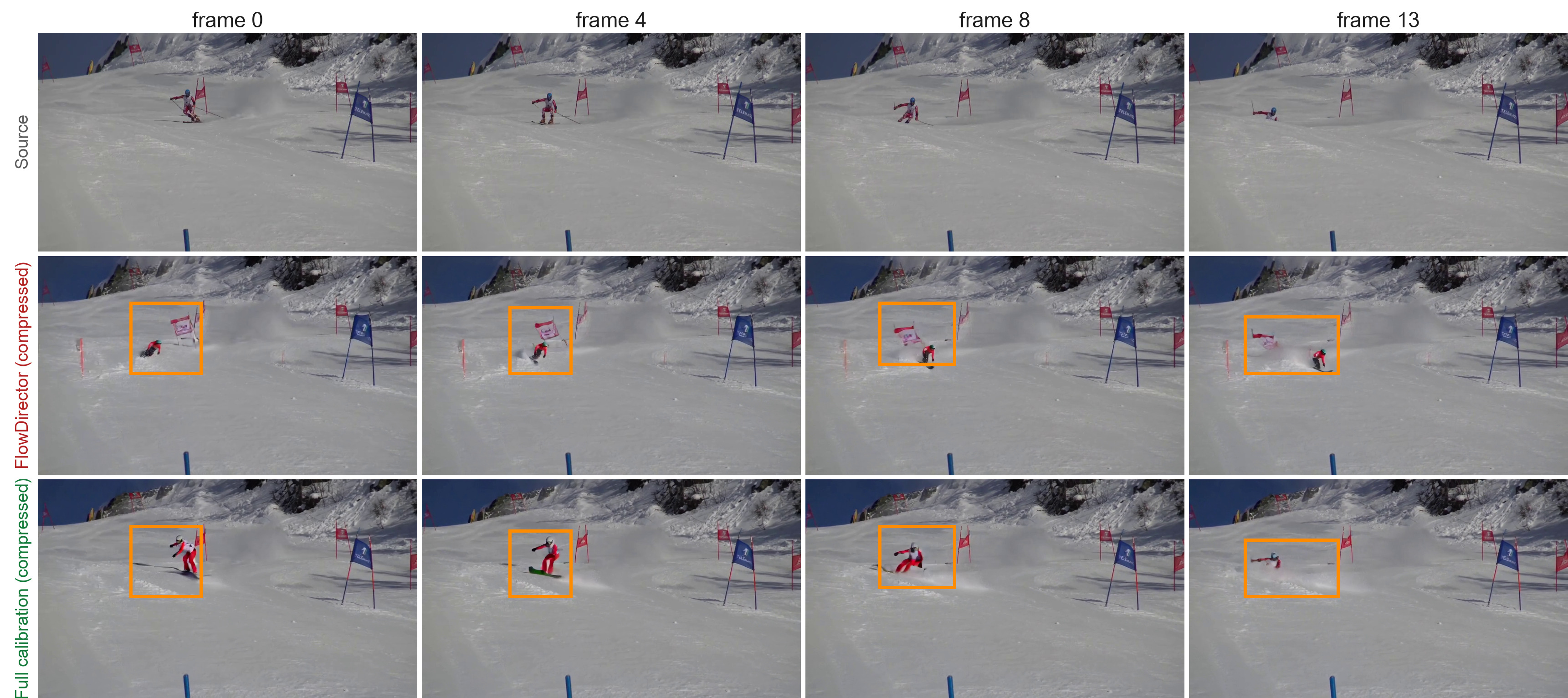}
\caption{Compressed-compute qualitative comparison at $n_{\mathrm{avg}}{=}1$ on the FiVE giant-slalom pair (skier to snowboarder) with shared seed, prompts, and initial noise. Orange boxes highlight the edited subject. FlowDirector's pooled mask dissolves the target into scattered red fragments, whereas MAFIC maintains a coherent snowboarder across all shown frames.}
\label{fig:navgqual}
\end{figure}

Table~\ref{tab:navgout} complements the mask-level velocity-averaging sweep in Table~\ref{tab:efficiency} with output-level metrics on the layer-selection subset. Reducing noise resamples leaves synthesis metrics and VLM edit success unchanged for both methods, while structure-sensitive metrics favor calibrated masks under compressed compute. Figure~\ref{fig:navgqual} shows a visual failure under single-sample compute where FlowDirector's pooled mask fragments the edited subject across the slope while MAFIC preserves a coherent snowboarder across every frame.

\begin{table}[t]
\centering
\caption{Output-level effect of reducing velocity averaging ($n_{\mathrm{avg}} \in \{4, 2, 1\}$) on the 25-video layer-selection subset under the standard suite of \citet{flowdirector2025} and FiVE's VLM edit-success protocol. Bold marks the better variant at each $n_{\mathrm{avg}}$. Every synthesis metric shifts by under one percent relative between $n_{\mathrm{avg}}{=}4$ and $n_{\mathrm{avg}}{=}1$ for both variants, while structure metrics favor calibration at $n_{\mathrm{avg}}{=}1$ ($Q_{edit}$ wins 18/25, $p{=}2.2\times10^{-2}$, and WarpSSIM wins 17/25).}
\label{tab:navgout}
\footnotesize
\setlength{\tabcolsep}{2.6pt}
\begin{tabular}{@{}llccccccc@{}}
\toprule
$n_{\mathrm{avg}}$ & Var. & \makecell{Frame\\Acc (\%)} & \makecell{Pick\\Score (\%)} & \makecell{CLIP-T\\($\times 10^{-2}$)} & \makecell{CLIP-F\\($\times 10^{-2}$)} & \makecell{Warp\\SSIM} & \makecell{$Q_{edit}$\\($\times 10^{-2}$)} & \makecell{Edit\\Succ (\%)} \\
\midrule
\multirow{2}{*}{4} & \textsc{pool} & 78.81 & 20.67 & 28.44 & \textbf{97.29} & 82.19 & 23.27 & 40.00 \\
 & \textsc{full} & \textbf{78.96} & \textbf{20.68} & \textbf{28.53} & 97.20 & \textbf{82.61} & \textbf{23.46} & \textbf{48.00} \\
\midrule
\multirow{2}{*}{2} & \textsc{pool} & \textbf{77.67} & \textbf{20.72} & 28.65 & \textbf{97.24} & 82.37 & 23.49 & $-$ \\
 & \textsc{full} & 76.53 & 20.70 & \textbf{28.70} & 97.21 & \textbf{82.76} & \textbf{23.65} & $-$ \\
\midrule
\multirow{2}{*}{1} & \textsc{pool} & \textbf{81.10} & \textbf{20.65} & 28.33 & \textbf{97.33} & 82.25 & 23.18 & 44.00 \\
 & \textsc{full} & 80.97 & 20.64 & \textbf{28.38} & 97.27 & \textbf{82.73} & \textbf{23.36} & \textbf{48.00} \\
\bottomrule
\end{tabular}
\end{table}

\FloatBarrier
\section{Mask Stability Traces}
\label{app:flicker}

\begin{figure}[ht]
\centering
\includegraphics[width=\linewidth]{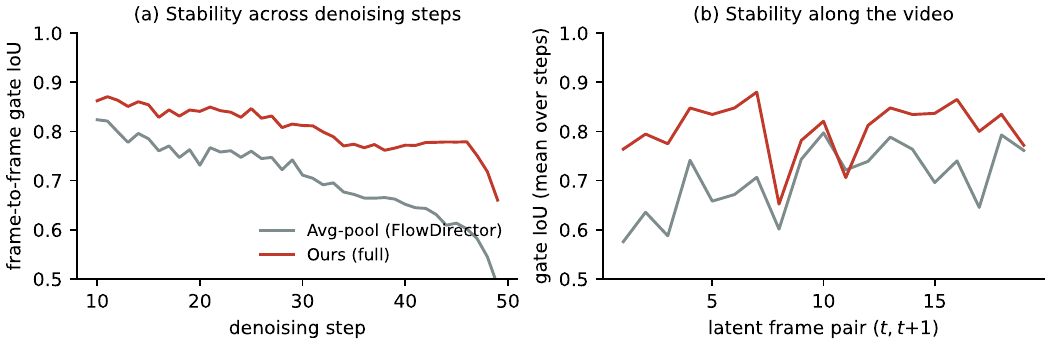}
\caption{In-pipeline edit-mask stability traces on \texttt{0001\_bus} (bus to jeep, 40 denoising steps). Panel (a) plots mean frame-to-frame IoU across denoising steps, where FlowDirector's pooling decays from $\approx 0.82$ to below $0.50$ while calibration holds near $0.80$. Panel (b) plots per-frame-pair IoU averaged over all 40 steps, showing uniform stabilization along the clip.}
\label{fig:app_flicker}
\end{figure}

Figure~\ref{fig:app_flicker} plots frame-to-frame IoU of the deployed edit mask across denoising steps and along latent frame pairs on a substitution video. Under FlowDirector's pooling, temporal overlap drops steadily during late denoising exactly as visual structure crystallizes, whereas MAFIC maintains steady overlap across the full trajectory and uniformly along the frame axis.

\FloatBarrier
\section{Per Video Results}
\label{app:pervideo}

\begin{figure}[ht]
\centering
\includegraphics[width=\linewidth]{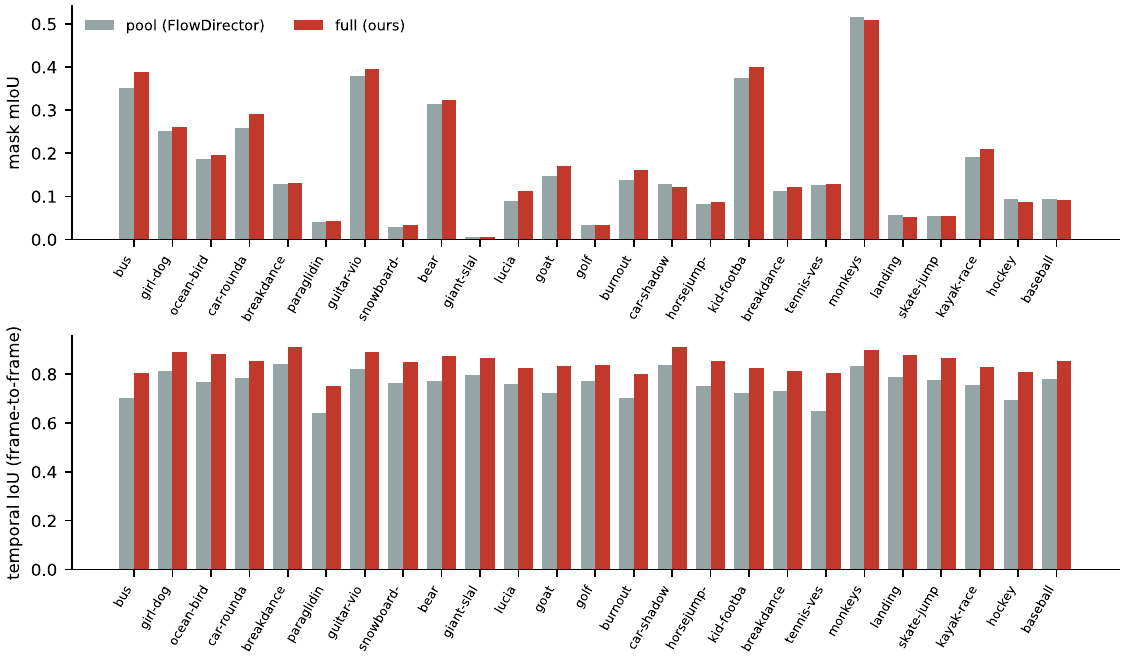}
\caption{Per-video mask comparison on the first 25 FiVE substitution pairs (18/25 mIoU wins with 1 tie, 25/25 temporal stability wins). Top reports mask mIoU against ground truth and bottom reports temporal stability for FlowDirector pooling (gray) versus MAFIC operator calibration (red).}
\label{fig:app_pervideo}
\end{figure}

\begin{figure}[ht]
\centering
\includegraphics[width=0.66\linewidth]{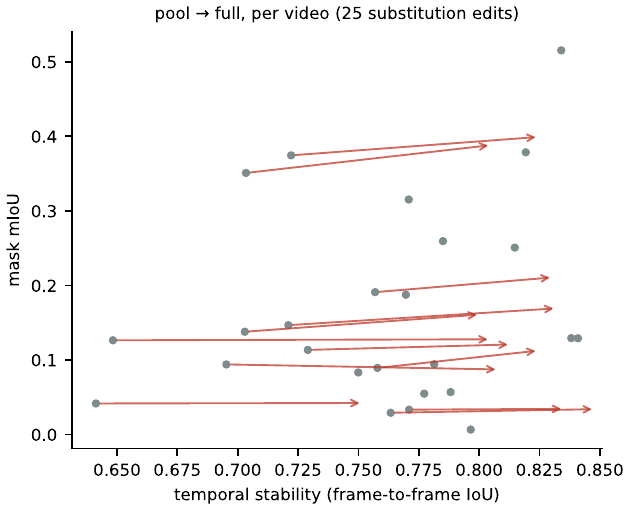}
\caption{Per-video trajectory from FlowDirector pooling (dot) to MAFIC calibration (arrowhead) on the temporal-stability versus mIoU plane for the 25-video substitution subset. All 25 arrows move rightward toward higher stability and most also rise in mask accuracy.}
\label{fig:app_scatter}
\end{figure}

Figures~\ref{fig:app_pervideo} and~\ref{fig:app_scatter} break down per-video mask mIoU and temporal stability on the substitution subset. Every clip shifts toward higher temporal stability and most simultaneously increase ground-truth mask overlap, matching the aggregate dataset trends in Table~\ref{tab:main}.

\FloatBarrier
\section{Qualitative Mask Overlays}
\label{app:overlays}

\begin{figure}[ht]
\centering
\includegraphics[width=\linewidth]{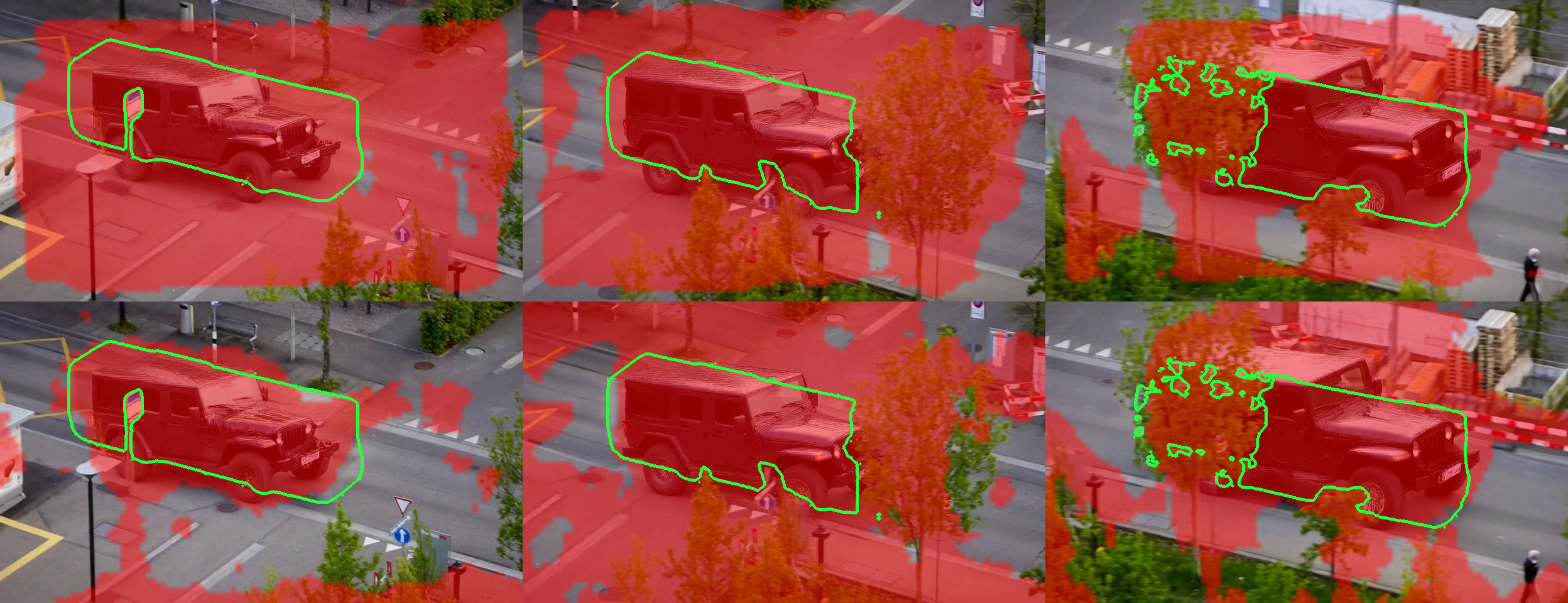}
\caption{Accumulated edit mask (red) versus ground-truth contour (green) on \texttt{0001\_bus} (bus to jeep). Top shows FlowDirector pooling and bottom shows MAFIC.}
\label{fig:app_overlay1}
\end{figure}

\begin{figure}[ht]
\centering
\includegraphics[width=\linewidth]{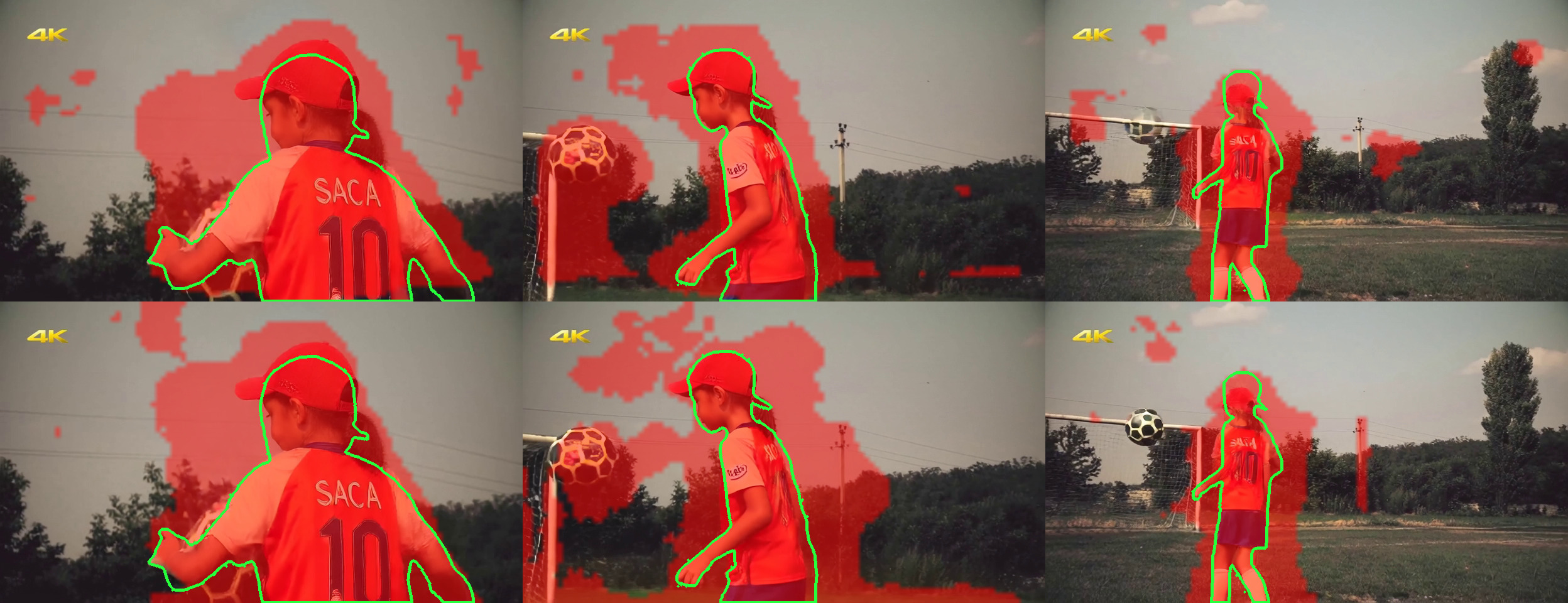}
\caption{Edit mask versus ground truth on \texttt{0017\_kid-football} ($+2.5$ mIoU points). Top shows pooling and bottom shows MAFIC.}
\label{fig:app_overlay2}
\end{figure}

\begin{figure}[ht]
\centering
\includegraphics[width=\linewidth]{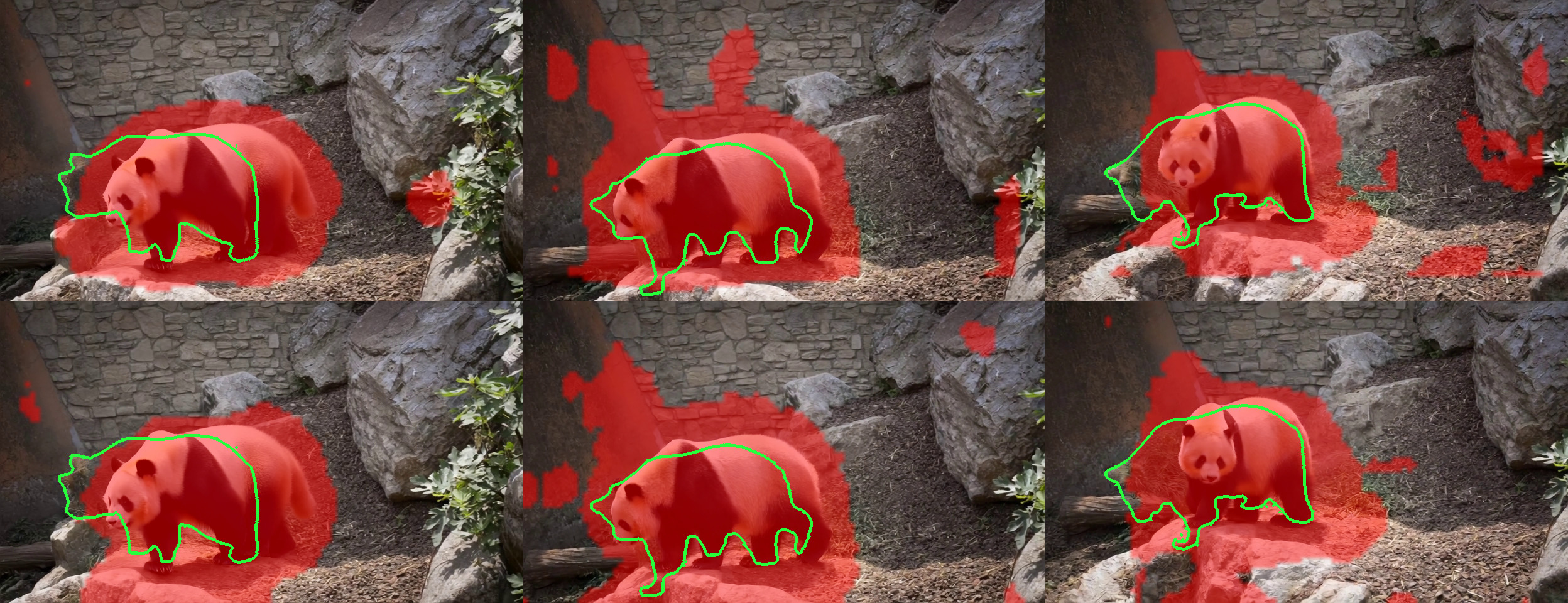}
\caption{Edit mask versus ground truth on \texttt{0009\_bear} (bear to tiger). Top shows pooling and bottom shows MAFIC tracking the articulated body with fewer detached background islands.}
\label{fig:app_overlay3}
\end{figure}

\begin{figure}[ht]
\centering
\includegraphics[width=\linewidth]{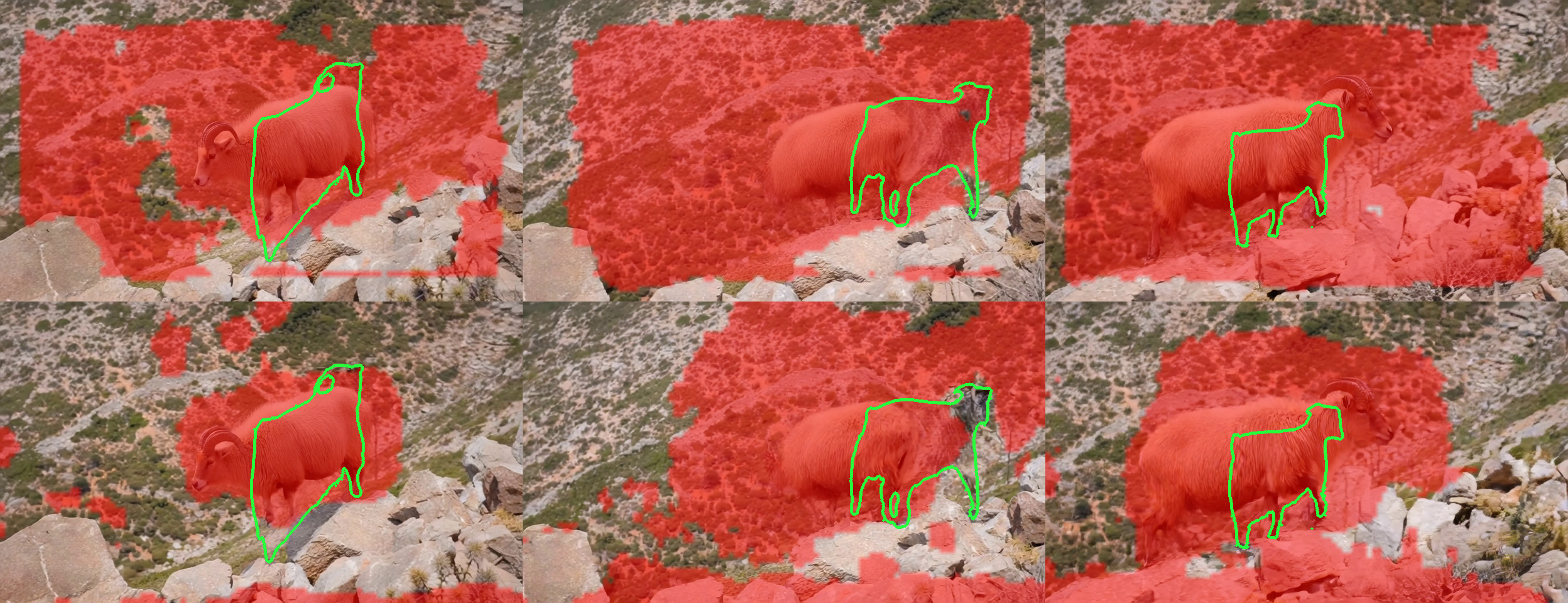}
\caption{Edit mask versus ground truth on \texttt{0012\_goat} (goat to sheep, $+2.2$ mIoU points). Top shows pooling and bottom shows MAFIC.}
\label{fig:app_overlay4}
\end{figure}

\begin{figure}[ht]
\centering
\includegraphics[width=\linewidth]{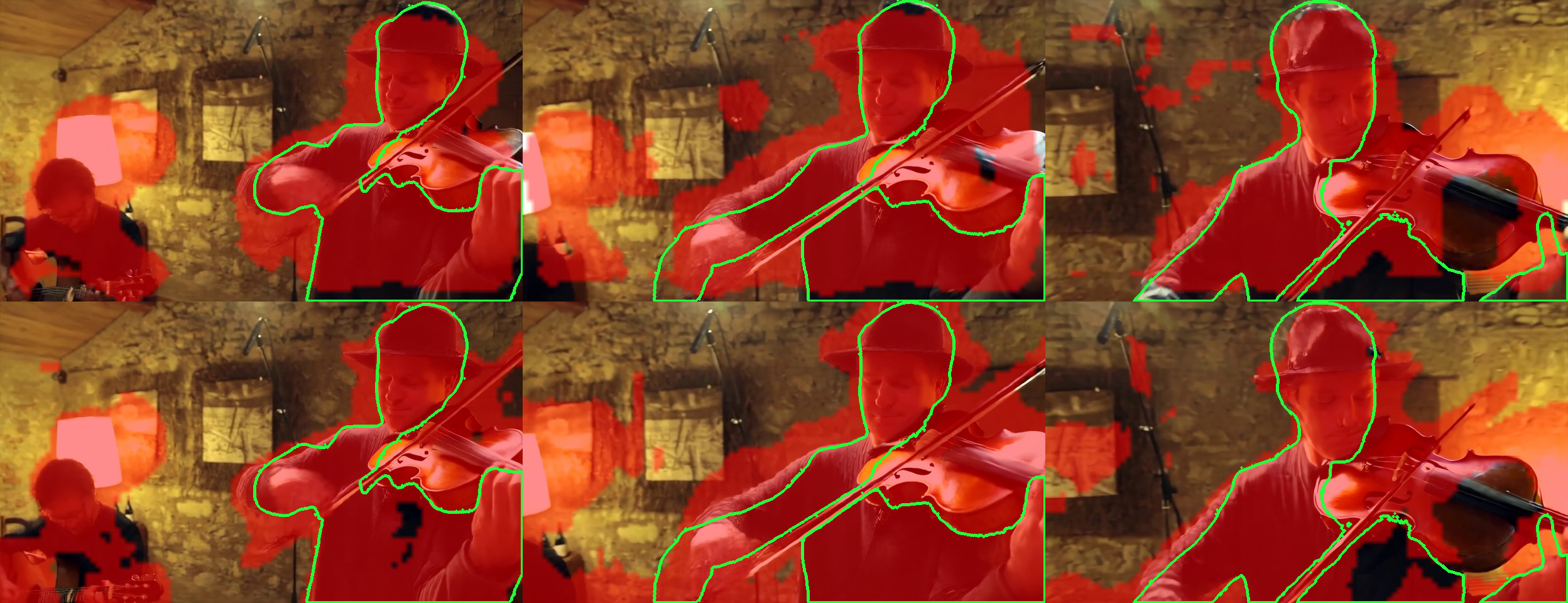}
\caption{Source-absent insertion on \texttt{0007\_guitar-violin} (musician wearing a hat). Because no hat exists in the source clip, the edit mask comes strictly from internal cross-attention. Top shows pooling and bottom shows MAFIC.}
\label{fig:app_overlay5}
\end{figure}

\begin{figure}[ht]
\centering
\includegraphics[width=\linewidth]{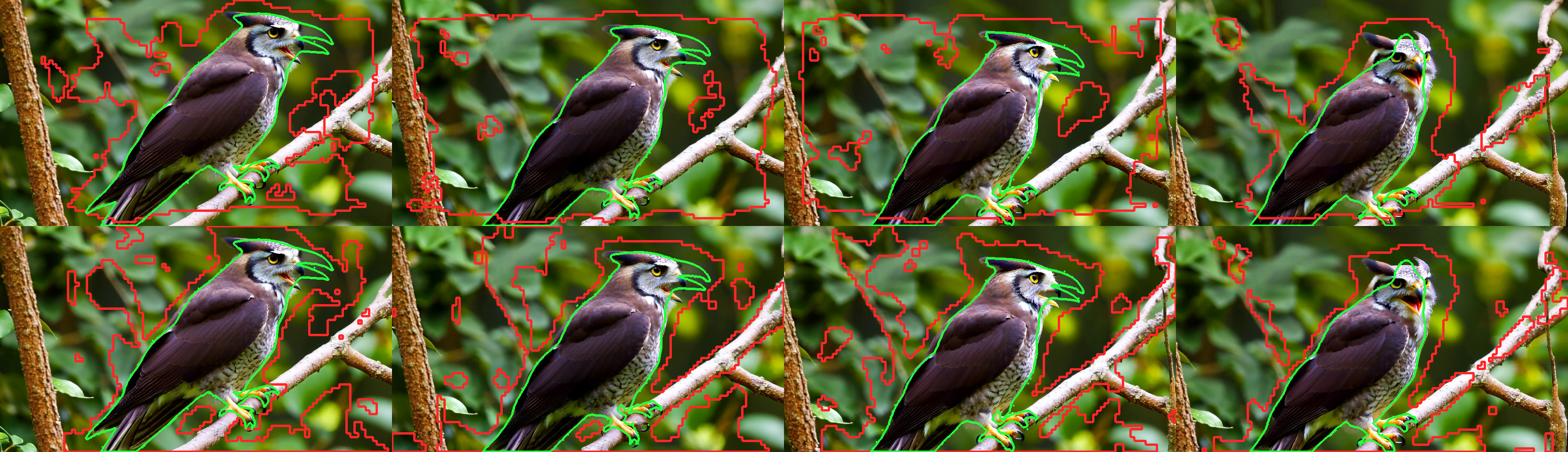}
\caption{Edit mask (red) versus ground truth (green) on generated clip \texttt{0095\_A\_crow} ($+4.8$ mIoU points). Top shows pooling with persistent background islands and bottom shows MAFIC.}
\label{fig:app_overlay6}
\end{figure}

\begin{figure}[ht]
\centering
\includegraphics[width=\linewidth]{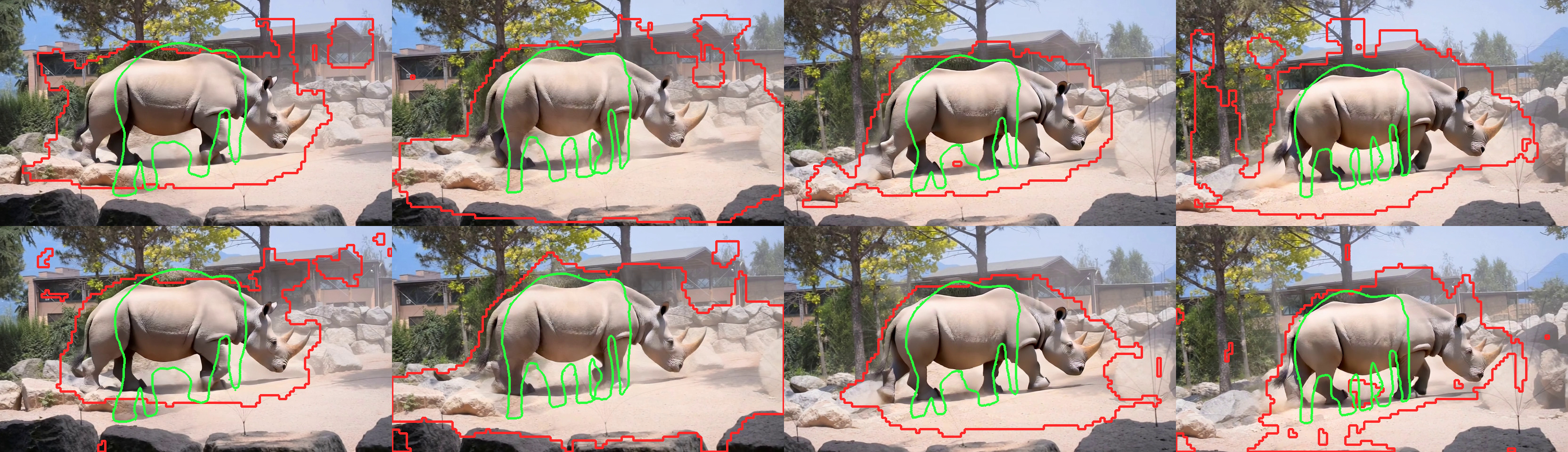}
\caption{Edit mask versus ground truth on \texttt{0062\_elephant} ($+3.3$ mIoU points). Top shows pooling and bottom shows MAFIC.}
\label{fig:app_overlay7}
\end{figure}

\begin{figure}[ht]
\centering
\includegraphics[width=\linewidth]{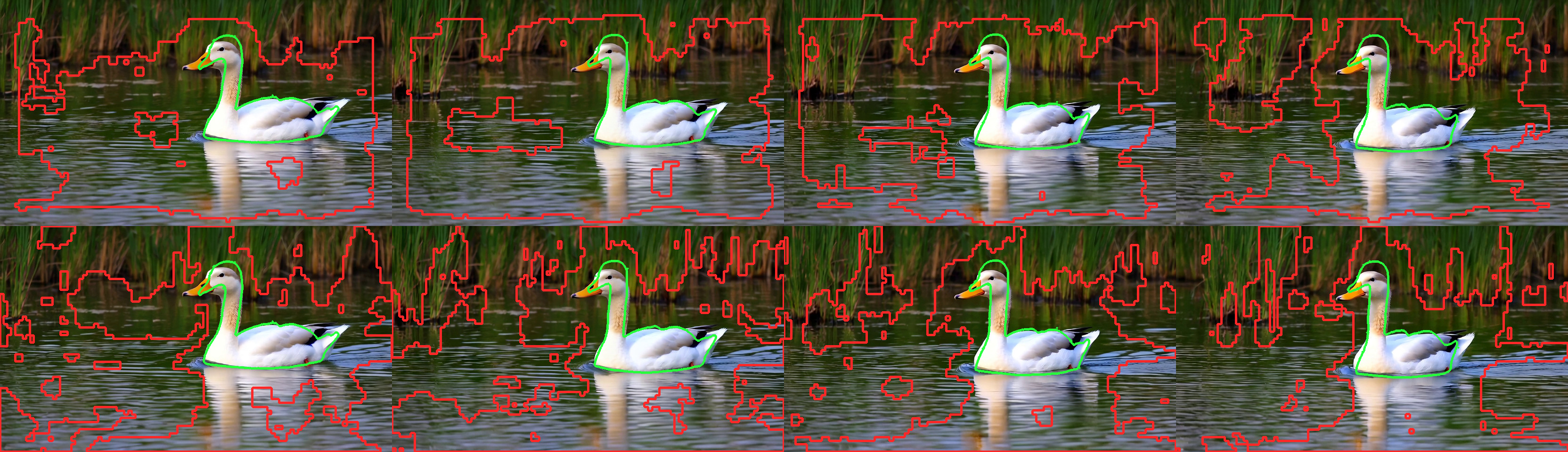}
\caption{Edit mask versus ground truth on \texttt{0094\_A\_swan} ($+3.4$ mIoU points). Top shows pooling and bottom shows MAFIC.}
\label{fig:app_overlay8}
\end{figure}

\begin{figure}[ht]
\centering
\includegraphics[width=\linewidth]{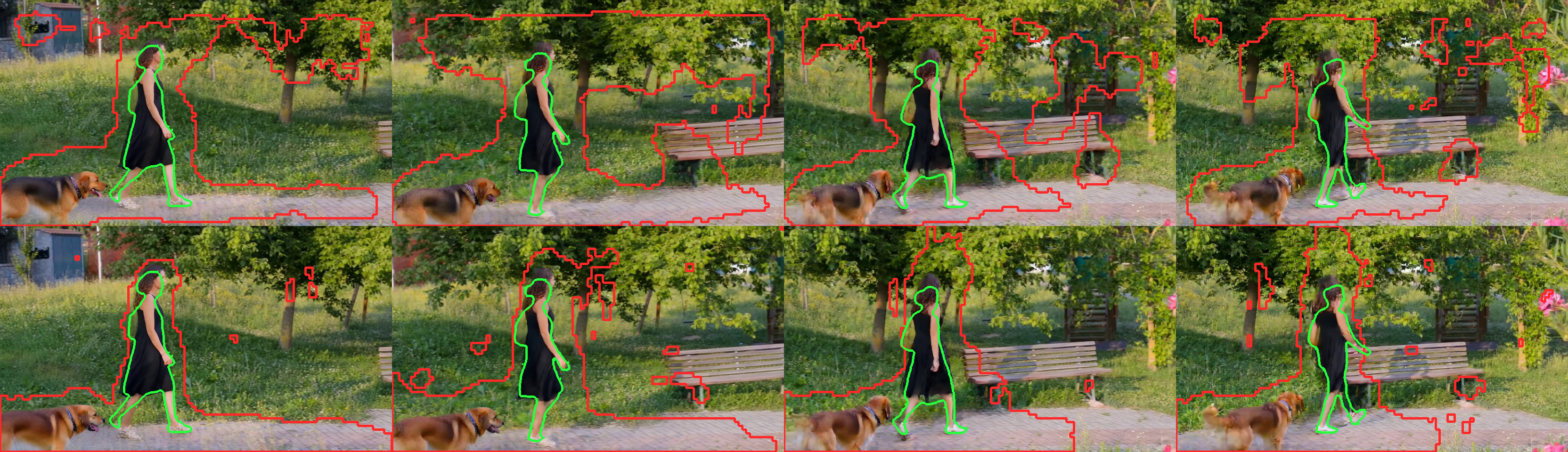}
\caption{Source-absent insertion on \texttt{0011\_lucia}. Top shows pooling and bottom shows MAFIC.}
\label{fig:app_overlay9}
\end{figure}

Figures~\ref{fig:app_overlay1} through~\ref{fig:app_overlay9} overlay the accumulated edit mask applied to $V_\Delta$ against ground-truth contours across real, generated, and source-absent insertion clips. Because FlowDirector unions masks across refinement rounds, the accumulated support over-covers by design to suppress background edits outside the union. Calibration yields tighter contours and removes detached background islands across both substitution and source-absent insertion videos.

\FloatBarrier
\section{Edited Video Strips}
\label{app:outputs}

\begin{figure}[ht]
\centering
\includegraphics[width=\linewidth]{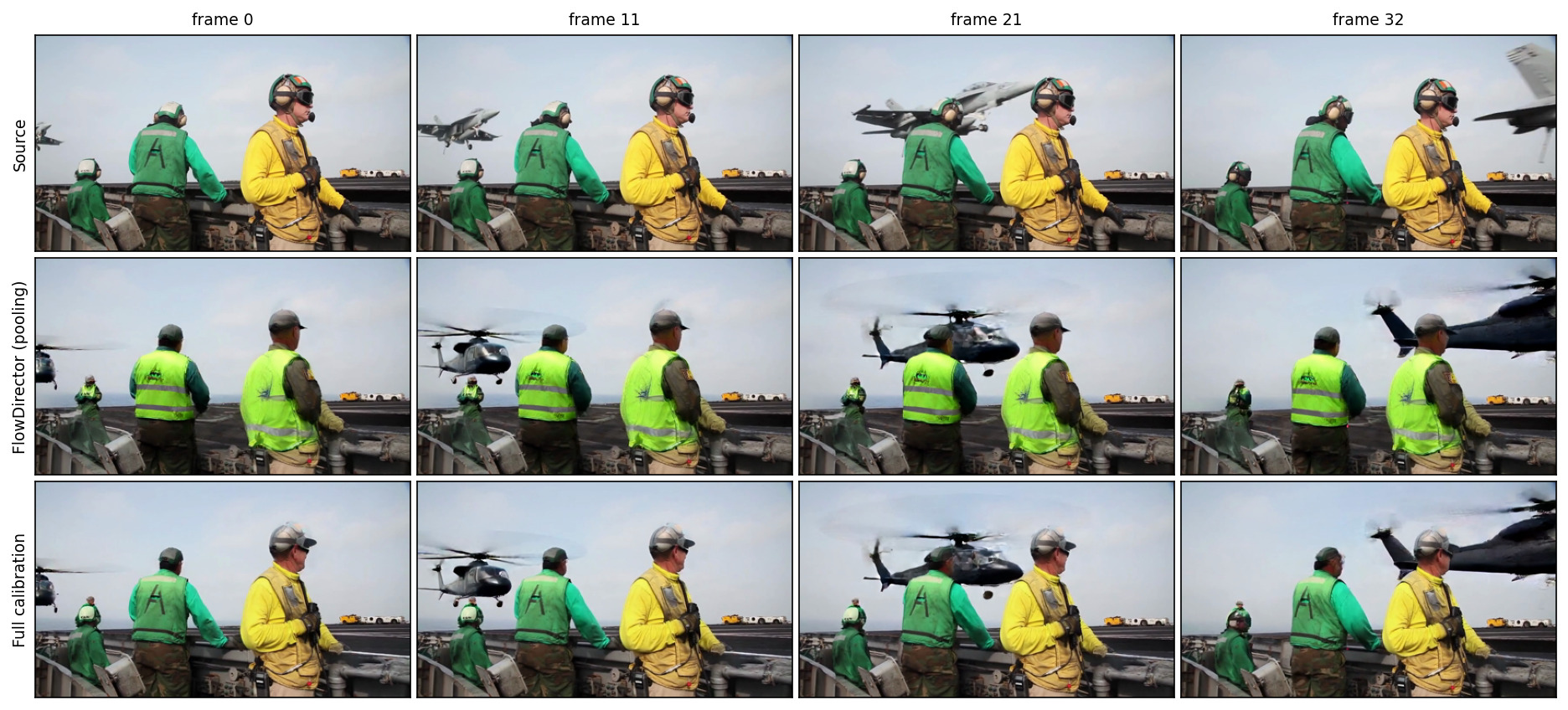}
\caption{Multi-frame strip on \texttt{0021\_landing} (plane to helicopter) showing source (top), FlowDirector pooling (middle), and full MAFIC calibration (bottom). FlowDirector repaints the crew member's shirt and headset far outside the aircraft while MAFIC leaves the crew intact.}
\label{fig:app_trip1}
\end{figure}

\begin{figure}[ht]
\centering
\includegraphics[width=\linewidth]{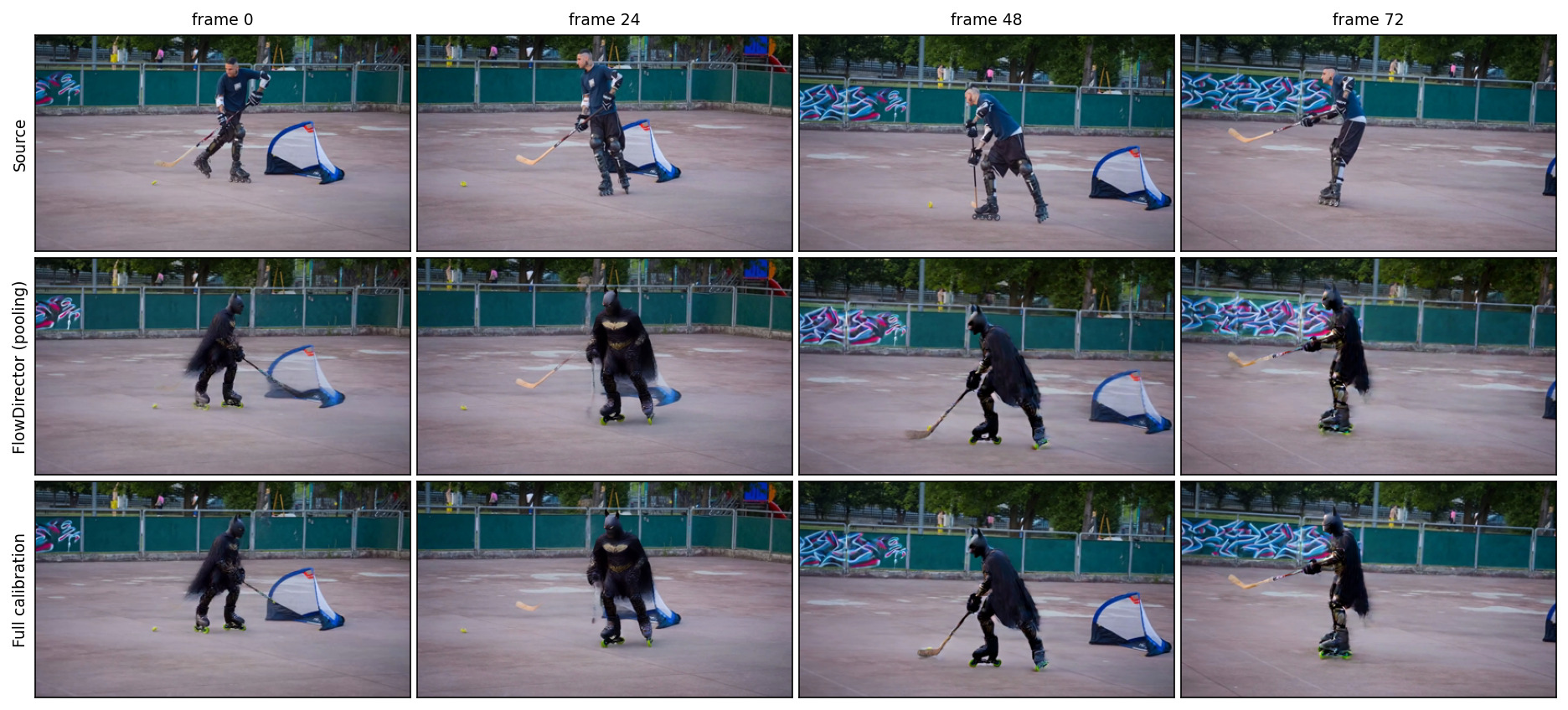}
\caption{Multi-frame strip on \texttt{0024\_hockey} (player to Batman) showing source (top), FlowDirector pooling (middle), and full MAFIC calibration (bottom). FlowDirector partially erases the goal net behind the skater while MAFIC preserves it.}
\label{fig:app_trip2}
\end{figure}

\begin{figure}[ht]
\centering
\includegraphics[width=\linewidth]{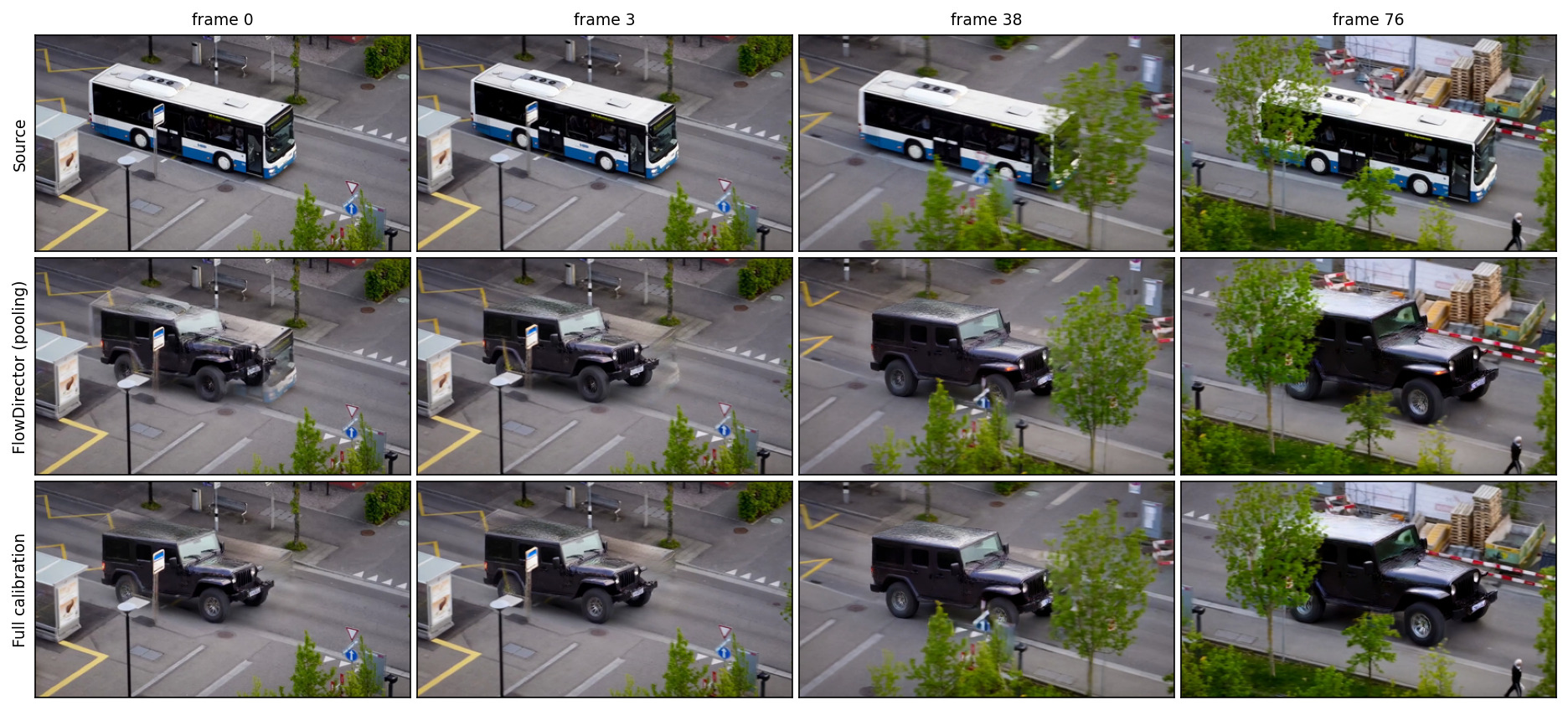}
\caption{Multi-frame strip on \texttt{0001\_bus} (bus to jeep) showing source (top), FlowDirector pooling (middle), and full MAFIC calibration (bottom). FlowDirector leaves a translucent bus ghost fused to the jeep's front in early frames whereas MAFIC renders cleanly from the opening frame.}
\label{fig:app_trip3}
\end{figure}

\begin{figure}[ht]
\centering
\includegraphics[width=\linewidth]{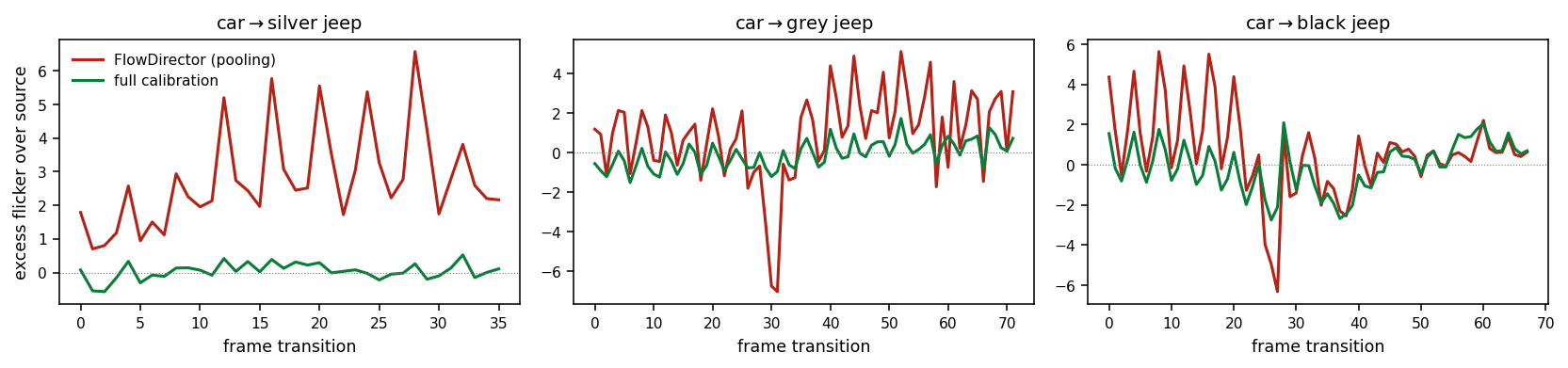}
\caption{Output-level temporal shimmer measured as excess frame-to-frame pixel change beyond source-video motion on 3 car-substitution edits with visually comparable stills. FlowDirector (red) shimmers continuously across the clip, whereas full MAFIC calibration (green) tracks the source motion baseline.}
\label{fig:app_outflicker}
\end{figure}

\begin{figure}[ht]
\centering
\includegraphics[width=\linewidth]{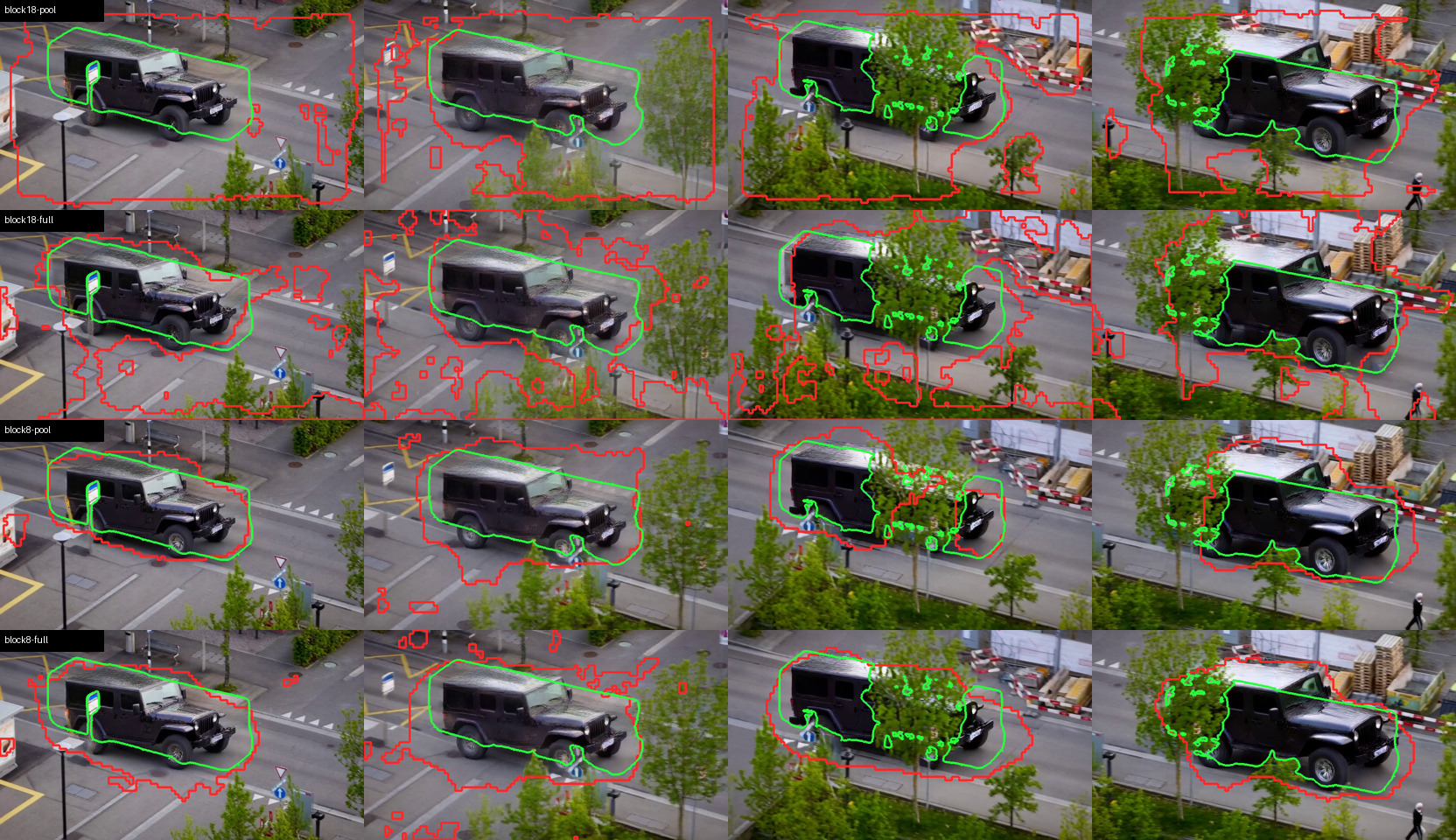}
\caption{Visual layer-selection comparison on \texttt{0001\_bus} showing accumulated edit masks (red) versus ground truth (green) for block 18 with pooling and calibration (top two rows, mIoU 0.35 and 0.39) versus nominated block 8 with pooling and calibration (bottom two rows, mIoU 0.55 and 0.50).}
\label{fig:app_blockcmp}
\end{figure}

Figures~\ref{fig:app_trip1} through~\ref{fig:app_trip3} expand the single-frame teaser comparison (Figure~\ref{fig:teaser}) into multi-frame edited strips showing source frames, FlowDirector pooling, and full MAFIC calibration. Both configurations generate the requested target object while diverging sharply on containment outside the subject. Figure~\ref{fig:app_outflicker} quantifies the temporal counterpart on substitution clips whose individual stills look comparable, showing output shimmer under FlowDirector versus source-level motion stability under calibration. Figure~\ref{fig:app_blockcmp} compares accumulated edit masks across all four combinations of extraction block and refinement operator from Table~\ref{tab:layersel}.

\FloatBarrier
\section{Open Vocabulary Detection}
\label{app:external}

Table~\ref{tab:external} documents the GroundingDINO-tiny evaluation on source frames of the FiVE insertion split referenced in Section~\ref{sec:exp_main}. For each insertion clip, we query the detector with the absent target noun, the full target phrase, and the present source subject as a control. The detector hallucinates an above-threshold box on every sampled frame of every clip, returning nearly the identical source-subject box on most videos and latching onto unrelated background objects on the rest. Sweeping the confidence threshold fails to separate absent-object hallucinations from genuine present-object detections, confirming that open-vocabulary detection provides no query-responsive mask signal in the source-absent regime.

\begin{table}[ht]
\centering
\caption{Open-vocabulary detection (GroundingDINO-tiny, every 8th source frame, standard threshold 0.25) queried for the absent target object on all 9 FiVE insertion videos. Det.\ is the fraction of frames returning an above-threshold box (100\% hallucination rate, mean confidence 0.49 vs.\ 0.86 for the present source-subject control). IoU scores that box against FiVE's whole-subject insertion mask. Agr.\ is the IoU between the absent-object box and the source-subject control box (0.91 to 0.995 on 6/9 videos, collapsing to 0.13 and 0.03 IoU on the two lowest-agreement videos). Raising the cutoff to 0.60 reduces absent-object detections only to 0.20 (IoU 0.12) while keeping present-object detection at 0.99. Querying the full target phrase gives mean IoU 0.457 and detection rate 1.00.}
\label{tab:external}
\small
\setlength{\tabcolsep}{4pt}
\begin{tabular}{@{}llcccc@{}}
\toprule
Video & Absent-Object Query & Det.\ $\downarrow$ & IoU & Conf. & Agr. \\
\midrule
\texttt{guitar-violin} & ``a hat'' & 1.00 & 0.126 & 0.41 & 0.16 \\
\texttt{bear} & ``a cap'' & 1.00 & 0.575 & 0.61 & 0.99 \\
\texttt{lucia} & ``a dog'' & 1.00 & 0.428 & 0.53 & 0.99 \\
\texttt{tennis-vest} & ``a bright yellow fedora'' & 1.00 & 0.027 & 0.43 & 0.01 \\
\texttt{cows} & ``a flower garland'' & 1.00 & 0.467 & 0.37 & 0.91 \\
\texttt{camel} & ``a big basket'' & 1.00 & 0.484 & 0.55 & 0.99 \\
\texttt{dog} & ``a crown'' & 1.00 & 0.486 & 0.50 & 0.99 \\
\texttt{car-turn} & ``a giant inflatable flamingo'' & 1.00 & 0.712 & 0.68 & 0.99 \\
\texttt{A\_dog} & ``sunglasses'' & 1.00 & 0.372 & 0.34 & 0.63 \\
\midrule
Mean & & 1.00 & 0.409 & 0.49 & 0.74 \\
\bottomrule
\end{tabular}
\end{table}

\end{document}